\documentclass[preprint,12pt]{elsarticle}

\usepackage{natbib}
\usepackage{amsmath,amssymb,amsfonts}
\usepackage{graphicx}
\usepackage{booktabs}
\usepackage{multirow}
\usepackage{xcolor}
\usepackage[colorinlistoftodos,prependcaption]{todonotes}
\PassOptionsToPackage{hyphens}{url}
\usepackage{hyperref}
\usepackage{cleveref}
\crefname{figure}{Figure}{Figures}
\crefname{table}{Table}{Tables}
\Crefname{figure}{Figure}{Figures}
\Crefname{table}{Table}{Tables}
\usepackage{microtype}
\usepackage{algorithm}
\usepackage{algorithmic}
\usepackage{subcaption}
\usepackage{enumitem}
\usepackage{longtable}

\journal{Medical Image Analysis}

\begin{document}
\begin{frontmatter}

\title{PathMambaVLM: Mamba-Driven Token Compression for
       Whole-Slide Pathology Vision-Language Models}

\author[uab]{Tien Dang}
\author[uab]{Truong-Son Hy\corref{cor}}
\cortext[cor]{Corresponding author}
\address[uab]{Department of Computer Science,
              The University of Alabama at Birmingham,
              Birmingham, AL 35294, USA}
\ead{thy@uab.edu}

\begin{highlights}
\item PathMambaVLM compresses gigapixel WSI patches into a fixed 41-token prefix.
\item LLM-side FLOPs stay constant as patch budget $N$ grows from 5k to 40k.
\item Achieves $78.05\%$ TCGA VQA accuracy at $N{=}40{,}960$ with over $4\times$ lower LLM-side FLOPs than SlideChat at $N{=}10{,}240$.
\item Contamination-aware evaluation on patient-disjoint WsiVQA$^*$ and CPTAC.
\item Coordinate grouping outperforms feature grouping on out-of-domain transfer.
\end{highlights}

\begin{abstract}
Whole-slide images (WSIs) in computational pathology contain tens of thousands of
tissue patches, far exceeding what contemporary multimodal large language models
(MLLMs) can process within a practical memory and compute budget.
Existing slide-level vision-language models pass a variable number of visual tokens
proportional to the input patch count into the language model, directly coupling the inference
cost to slide size.
We propose PathMambaVLM, a Mamba-based encoder that compresses an arbitrary number
of WSI patch embeddings into a \emph{fixed-length} visual prefix, fully decoupling
the LLM inference cost from slide size.
The model is trained in two stages, vision-language alignment followed by
LoRA-based instruction tuning, and supports an optional memory extension.
On SlideBench-VQA (TCGA), PathMambaVLM achieves $78.05\%$ overall accuracy
with over $4\times$ lower LLM-side inference FLOPs than existing slide-level VLMs.
The model achieves an unweighted average $55.86\%$ in seven sub-tasks on the
out-of-domain SlideBench-VQA (BCNB) without any in-domain training data.
Our experiments demonstrate that a fixed-length visual prefix achieves competitive
accuracy with substantially lower compute, offering a scalable path toward
deploying slide-level vision-language models in resource-constrained clinical settings.
Our source code is publicly available at \url{https://github.com/HySonLab/pathmamba-vlm}.
\end{abstract}


\end{frontmatter}

\section{Introduction}
\label{sec:intro}

\begin{figure}[t]
    \centering
    \includegraphics[width=\columnwidth]{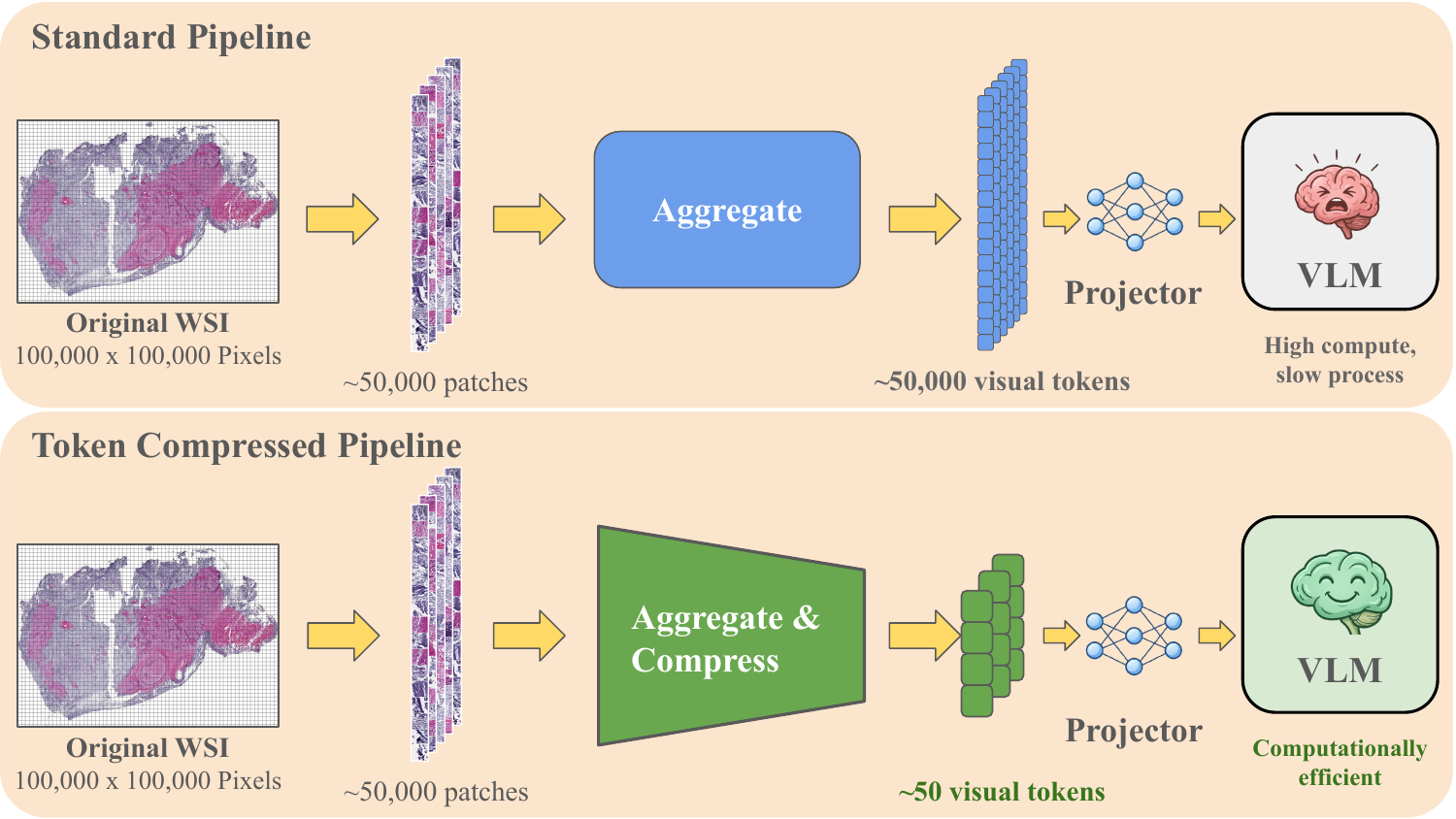}
    \caption{Standard WSI pipelines pass all ${\sim}50{,}000$ patch tokens to the VLM. PathMambaVLM compresses them into ${\sim}50$ visual tokens, decoupling LLM-side compute from slide size.}
    \label{fig:motivation}
\end{figure}

Computational pathology digitizes resected tissue into whole-slide images (WSIs),
gigapixel-resolution scans that allow pathologists to examine cellular architecture
at multiple magnification levels, identify malignant regions, and correlate 
visual findings with clinical outcomes
\citep{campanella2019clinical,song2023ai}.
A clinical reporting workflow involves an initial low-magnification scan to locate
suspicious regions, followed by a targeted high-magnification inspection of
diagnostically relevant foci.
Automated assistance for this workflow requires a system that can reason over the
entire slide at diagnostic resolution while respecting the latency and resource
constraints of clinical deployment.

Recent AI tools have assisted in cancer detection, grading, and subtyping
\citep{niazi2019digital,lu2021origins}.
However, most operate on isolated patches or on compact slide-level embeddings
produced by weakly supervised aggregators.
Adapting generative multimodal large language models (MLLMs) to the WSI context
would enable richer natural-language interactions, including open-ended question
answering and free-text report generation, but introduces fundamental computational
challenges that we describe next.

A single WSI tiled at $20\times$ magnification into $224 \times 224$ patches
commonly yields $N = 10{,}000$--$50{,}000$ tissue patches after background removal.
Passing all $N$ patch embeddings as visual tokens to a large language model (LLM)
incurs $\mathcal{O}(N^2)$ cost of self-attention.
In $N = 40{,}960$ patches, SlideChat \citep{chen2025slidechat} requires
an estimated $133.3$\,T LLM-side FLOPs and over $22$\,GB peak GPU memory,
exceeding the capacity of a single A100-40\,GB accelerator at that budget.
This coupling between slide size and LLM cost prevents both fine-tuning and
inference from scaling to larger cohorts or higher patch densities.

Existing approaches fall into two categories, each with distinct limitations.
Patch-level MLLMs such as LLaVA \citep{liu2023llava},
LLaVA-Med \citep{li2023llavamedNeurIPS}, and
Quilt-LLaVA \citep{seyfioglu2024quiltcvpr} analyze single tissue crops and
, therefore, lack the slide-level context required for tasks such as staging,
grading, and receptor-status determination.
Slide-level aggregators \citep{ilse2018abmil,transmil,mambamil} produce a single
compact embedding per slide for classification or survival prediction, but do not
generate a structured multi-token representation compatible with autoregressive
language models.

Methods that connect slide-level aggregation to LLMs
\citep{chen2025slidechat,liang2025wsi} pass thousands of patch tokens directly
into the language model, inheriting the quadratic scaling problem.
Token compression approaches
\citep{pathalign,lyu2025efficient,chen2026tc,guo2025focus,wisefuse,alvar2025divprune,huang2026act}
reduce the number of visual tokens, but all produce a prefix whose length is
proportional to $N$ or to a selected fraction of $N$.
Consequently, LLM-side FLOPs and memory remain slide-size-dependent.
To the best of our knowledge, no prior slide-level VLM produces a visual prefix
whose length is strictly independent of the number of patches on the slide.

To address this gap, this paper investigates the following hypothesis:
a Mamba-based spatial grouping compressor can produce a fixed-length visual prefix
carrying sufficient diagnostic information to match or surpass slide-level VLMs
that pass far more tokens to the language model, while keeping LLM-side compute
constant as patch count grows.

We present PathMambaVLM, an efficient slide-level VLM organized around this
fixed-budget principle.
The specific contributions are as follows.

\begin{enumerate}[leftmargin=*]
\item \textbf{Fixed-budget, slide-size-independent LLM interface.}
PathMambaVLM produces a prefix of 41 visual tokens ($2G{+}1 = 41$ for $G{=}20$
groups) regardless of the number of patches $N$, enabling coverage of $4\times$
more tissue patches ($N{=}40{,}960$ vs.\ SlideChat's $N{=}10{,}240$) with over
$4\times$ lower LLM-side FLOPs (41 vs.\ 256 tokens in the LLM forward pass).
An optional $K{=}8$-slot detached group memory extends the prefix to 49 tokens
for in-domain workloads.

\item \textbf{Contamination-aware external validation.}
We identify that $80.2\%$ of the standard WSI-VQA \citep{chen2024wsivqa} test
patients overlap the SlideInstruct training set, construct a patient-disjoint
subset WsiVQA$^{\star}$, and additionally evaluate in a fully external CPTAC
cohort (CM, LSCC, LUAD, UCEC), enabling a cleaner generalization assessment.

\item \textbf{Design-space study.}
We provide ablations across grouping modality, number of groups $G$, BiMamba
depth $L$, memory-bank eviction policy, and maximum patch budget, giving empirical
guidance for efficient Mamba-based WSI token compression.
\end{enumerate}

\section{Related Work}
\label{sec:related}

\subsection{Weakly Supervised WSI Analysis and MIL}
\label{sec:related:mil}

Whole-slide image analysis has long been framed as a weakly supervised problem in
which bag-level labels supervise a model that must aggregate information from tens
of thousands of unlabeled patches, for which multiple instance learning (MIL) is
the natural framework.
Early attention-based aggregators establish the encode-then-pool pipeline:
ABMIL \citep{ilse2018abmil} introduced softmax-weighted permutation-invariant
pooling, DSMIL \citep{li2021dual} paired a max-pooling instance stream with a
similarity-weighted bag stream, CLAM \citep{Lu2021} added clustering-constrained
attention branches, and DTFD-MIL \citep{zhang2022dtfd} introduced pseudo-bags to
ease the bag-to-instance imbalance under limited slide counts.

Transformer-based aggregators model inter-patch dependencies:
TransMIL \citep{transmil} applies self-attention across all patches, HIGT
\citep{higt} couples graph and Transformer branches for bidirectional cross-scale
interaction, and LongMIL \citep{LiRethinking} redesigns attention with local windows
and global tokens for long-context slides, though all incur $\mathcal{O}(N^2)$ cost.
Hierarchical pre-training extends this to gigapixel scales: HIPT \citep{chen2022hipt}
applies hierarchical self-supervised ViT learning at patch, region, and slide
resolution, and CHIEF \citep{wang2024chief} trains a universal foundation model
for cancer detection across organ types and staining protocols.
Graph-based aggregators encode patches as nodes to capture spatial and relational
context \citep{li2024dynamic}: Patch-GCN \citep{chen2021whole} constructs a
cell-graph over detected nuclei for survival prediction, WiKG \citep{li2024wikg}
dynamically updates a knowledge graph from patch embeddings for slide
classification, and SlideGCD \citep{yu2024slidegcd} distills cross-modal graph
knowledge from text descriptions to guide WSI representation learning.

\textbf{State space models offer a linear-complexity alternative:}
MambaMIL \citep{mambamil} reorders patch sequences to improve long-range modeling,
2DMamba \citep{zhang20252dmamba} preserves 2D spatial continuity through a
structured scan, GMMamba \citep{zheng2025gmmamba} adds spatial grouping and
intra-group masking to prune uninformative patches before aggregation, M3amba
\citep{zheng2025m3amba} augments Mamba with a memory bank to counter cross-group
forgetting, and KMG-Mamba \citep{DuaMin_Knowledgeguided_MICCAI2025} fuses
class-aware graph priors with Mamba for cross-scale interaction.
Despite strong classification performance, these aggregators produce a single
slide-level embedding for prediction rather than the structured multi-token output
that generative language-model fine-tuning requires.

\subsection{Vision-Language Models in Pathology}
\label{sec:related:vlm}

LLaVA \citep{liu2023llava} established the foundational architecture of pairing a
vision encoder with a projection layer to convert image features into visual tokens
for a language model.
LLaVA-Med \citep{li2023llavamedNeurIPS} adapted this framework to biomedicine
through curriculum fine-tuning on 15 million biomedical image-caption pairs.
Quilt-LLaVA \citep{seyfioglu2024quiltcvpr} specialized further for histopathology
by constructing instruction-following pairs from educational pathology videos.
Both operate on isolated patch crops and lack slide-level context.
PathChat \citep{lu2024pathchat} and UNI \citep{chen2024uni} extend patch-level
modeling with large-scale pathology pre-training, achieving strong tile-level
performance, but neither addresses the slide-level reasoning that requires
integrating spatial context across tens of thousands of patches.

SlideChat \citep{chen2025slidechat} connected slide-level aggregation to a
language model by feeding large numbers of patch tokens directly to the LLM.
WSI-LLaVA \citep{liang2025wsi} first encodes the slide with a LongNet-based
encoder before passing global features to the language model.
MLLM-HSWI \citep{Alawode_2026_CVPR} extends this line by hierarchically modeling the slide
 on the cell, patch, region, and whole-slide scales.
While effective, all three rely on dense self-attention over thousands of tokens,
incurring quadratic cost that limits practical fine-tuning of large language models.

\subsection{Token Compression for Long-Sequence VLMs}
\label{sec:related:compression}

Token compression before the language model is essential in the WSI domain.
ToMe \citep{bolya2022tome} merges similar tokens within the vision encoder via
bipartite matching, FastV \citep{fastv} prunes low-attention tokens within the LLM,
and DivPrune \citep{alvar2025divprune} selects a maximally diverse subset.
MMP \citep{mmp2024} reduces tens of thousands of patch features to morphological
prototypes through Gaussian mixture modeling.
PathAlign \citep{pathalign} introduces a Q-Former bottleneck \citep{blip2} to
bridge patch features with language model inputs.
TCP-LLaVA \citep{lyu2025efficient} compresses visual and textual tokens jointly,
demonstrating that question-conditioned compression benefits VQA.
TC-SSA \citep{chen2026tc} routes patches to semantic slots through sparse gating.
HistoSelect \citep{huang2026act} uses a hierarchical selector conditioned on the
clinical question to dynamically identify the most relevant patch tokens.

A critical observation is that all prior methods produce a visual prefix whose
length remains proportional to $N$ or to the fraction of selected patches.
This coupling between prefix length and slide size means LLM-side FLOPs and
memory still grow with $N$.
PathMambaVLM produces a strictly fixed 41-token prefix regardless of $N$.

Unlike PathAlign's Q-Former bottleneck~\citep{pathalign,blip2}, which requires
a fixed set of learned queries and is sensitive to query initialization,
PathMambaVLM derives its $G$ group anchors from spatial K-Means clustering,
preserving interpretable tissue-region correspondence without additional learned
queries.
The affinity weighting in the CGF module (\cref{sec:method:cgf}) acts as a
data-driven slot selector, achieving the fixed-output-dimension property through
spatial structure rather than learned compression.

\subsection{State Space Models for WSI}
\label{sec:related:ssm}

Mamba \citep{mamba} processes sequences via input-dependent recurrences in linear
time and constant memory, making it well-suited to long WSI patch sequences.
MambaMIL \citep{mambamil} applies Mamba to reordered patch sequences for
slide-level classification.
2DMamba \citep{zhang20252dmamba} extends this with a spatially structured scan
that preserves 2D tissue continuity.
GMMamba \citep{zheng2025gmmamba} introduces spatial grouping with intra-group
selective masking to prune uninformative patches.
M3amba \citep{zheng2025m3amba} augments each group with a per-group memory bank
to reduce cross-group forgetting.
KMG-Mamba \citep{DuaMin_Knowledgeguided_MICCAI2025} fuses class-aware graph
priors with Mamba for cross-scale interaction.
PathMambaVLM adapts GMMamba's grouping and M3amba's memory concept to produce a
fixed-length multi-token prefix for a frozen language model rather than a single
classification embedding.

\section{Methods}
\label{sec:method}

\begin{figure*}[t]
\centering
\includegraphics[width=\linewidth]{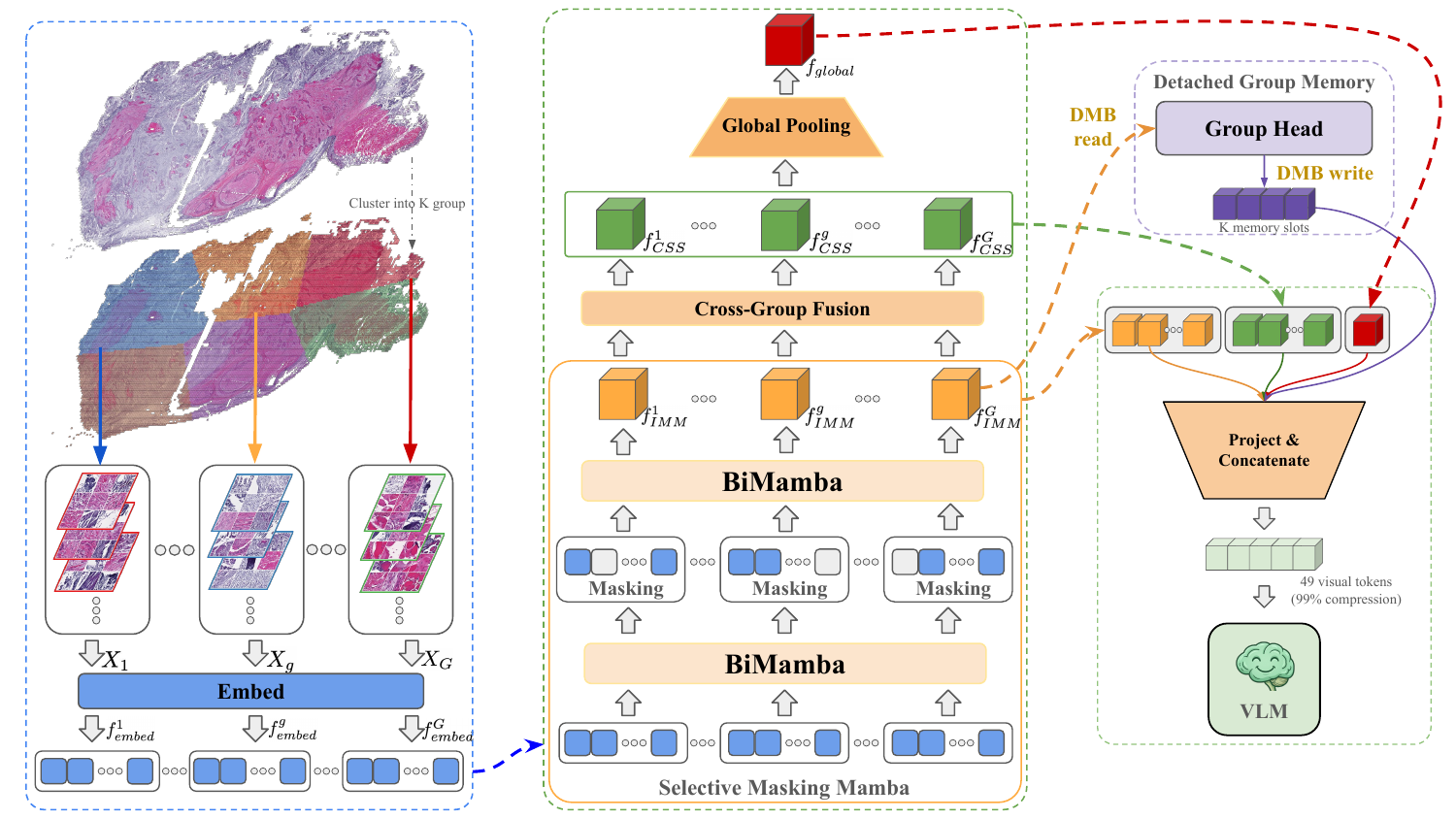}
\caption{Overview of \textbf{PathMambaVLM}. Patches are grouped via K-Means, compressed by SMM and CGF, and projected into $41$ visual tokens ($49$ with the optional DGM), compressing ${\geq}99\%$ of up to $40{,}960$ patch tokens into a fixed-size LLM prefix.}
\label{fig:overview}
\end{figure*}

\subsection{Problem Formulation}
\label{sec:method:problem}

Let $\mathcal{W}$ denote a whole-slide image.
After tiling $\mathcal{W}$ into non-overlapping $224 \times 224$ crops and removing
tissue-free patches with CLAM \citep{Lu2021}, the retained patches are encoded with
the frozen CONCH \citep{lu2024conch} vision encoder, yielding a feature sequence
$\mathbf{X} = \{\mathbf{x}_1, \dots, \mathbf{x}_N\}$ with
$\mathbf{x}_i \in \mathbb{R}^{d}$ where $d = 512$.
Each patch has an associated 2D centroid coordinate
$\mathbf{c}_i \in \mathbb{R}^2$ in the slide coordinate system.
The number of retained patches $N$ varies per slide and may reach tens of
thousands.

Given $\mathbf{X}$ and a natural-language question $Q$, the goal is to produce
a correct answer $\hat{A}$.
A frozen LLM of embedding dimension $D$ is used for language generation.
The encoder maps $\mathbf{X}$ to a compact visual prefix
$\mathbf{Z} \in \mathbb{R}^{T \times D}$ with $T \ll N$.
$\mathbf{Z}$ is concatenated with the tokenized question and consumed autoregressively by the LLM.
The central design constraint is that $T$ must be a fixed constant independent
of $N$, so that LLM-side FLOPs scale with $T$ alone.

\subsection{Spatial Grouping}
\label{sec:method:grouping}

The $N$ patches are partitioned into $G$ spatially coherent groups by applying
Lloyd's K-Means algorithm \citep{lloyd1982kmeans} to either
(a) the two-dimensional centroid coordinates $\mathbf{c}_i$
(\emph{coordinate grouping}) or
(b) the CONCH patch features $\mathbf{x}_i$
(\emph{feature grouping}).
Feature grouping is used as the default.

The assignment is:
\begin{equation}
\ell_i =
  \underset{g \in \{1,\dots,G\}}{\arg\min}
  \;\|\phi(\mathbf{x}_i, \mathbf{c}_i) - \boldsymbol{\mu}_g\|_2^2,
\label{eq:kmeans}
\end{equation}
where $\phi$ selects either $\mathbf{c}_i$ or $\mathbf{x}_i$ depending on the
grouping modality and $\boldsymbol{\mu}_g$ is the centroid of group $g$.
For slides with very few patches, $G$ is adaptively reduced to ensure each group
contains at least a minimum number of patches.
The K-Means seed is fixed at 42 across all experiments.

The $G$ groups are sorted in raster-scan order by their spatial centroid:
\begin{equation}
\mathrm{key}_g = \mu_g^y \cdot \rho + \mu_g^x,
\qquad \rho > \max_g \mu_g^x,
\label{eq:raster}
\end{equation}
where $\mu_g^y$ and $\mu_g^x$ are the row- and column-mean coordinates of group
$g$ and $\rho$ exceeds the slide's maximum column extent, so that
\cref{eq:raster} sorts primarily by row and secondarily by column.
This deterministic inter-group ordering stabilizes hidden-state accumulation in
the selective masking stage and makes the memory-bank writes reproducible across
training iterations.

\subsection{Selective Masking Mamba (SMM)}
\label{sec:method:smm}

Each ordered group $g \in \{1, \dots, G\}$ produces a subsequence
$\mathbf{X}_g \subset \mathbf{X}$ of variable length $N_g$.
Groups are processed independently rather than as a padded batch, since K-Means can
yield heavily imbalanced cluster sizes.

A first BiMamba layer contextualizes all patches within the group via a residual
recurrence:
\begin{equation}
\tilde{\mathbf{X}}_g =
    \mathrm{BiMamba}_1(\mathbf{X}_g) + \mathbf{X}_g.
\label{eq:bimamba1}
\end{equation}

An attention head then scores each patch by diagnostic relevance:
\begin{equation}
s_i = \sigma\!\left(
      \mathbf{W}_2\,\tanh(\mathbf{W}_1\,\tilde{\mathbf{x}}_i)
      \right),
\label{eq:scores}
\end{equation}
where $\mathbf{W}_1 \in \mathbb{R}^{d_h \times d}$,
$\mathbf{W}_2 \in \mathbb{R}^{1 \times d_h}$, and $\sigma$ denotes the sigmoid
function, giving a per-patch relevance score $s_i \in (0,1)$.
The lowest-scoring fraction $m_r$ is zeroed via a binary mask
$\mathbf{m}_g \in \{0,1\}^{N_g}$, retaining
$\lfloor(1-m_r)N_g\rfloor$ patches.
The remaining $L{-}1$ BiMamba layers process the survivors:
\begin{equation}
\hat{\mathbf{X}}_g =
    \mathrm{BiMamba}_{2:L}(\tilde{\mathbf{X}}_g \odot \mathbf{m}_g)
    + \tilde{\mathbf{X}}_g \odot \mathbf{m}_g.
\label{eq:bimamba2}
\end{equation}

A second attention head pools the surviving patches into one representative vector
per group:
\begin{align}
\beta_i &= \mathrm{softmax}\!\left(
           \mathbf{W}_4\,\tanh(\mathbf{W}_3\,\hat{\mathbf{x}}_i)
           \right),
\label{eq:beta} \\
\mathbf{f}^g_{\mathrm{SMM}} &=
    \sum_{i \in \hat{g}} \beta_i\, \hat{\mathbf{x}}_i,
\label{eq:imm_pool}
\end{align}
where $\hat{g}$ indexes the surviving patches in group $g$.
The stacked SMM representations are
$\mathbf{F}_{\mathrm{SMM}} = [\mathbf{f}^1_{\mathrm{SMM}}; \dots;
\mathbf{f}^G_{\mathrm{SMM}}] \in \mathbb{R}^{G \times d}$.

\subsection{Cross-Group Fusion (CGF)}
\label{sec:method:cgf}

The CGF module fuses the $G$ SMM group vectors into super-features that carry
slide-level context.
A max-pooled global summary is first computed:
\begin{equation}
\mathbf{f}_{\max} =
    \max_{g \in \{1,\dots,G\}} \mathbf{f}^g_{\mathrm{SMM}},
\label{eq:maxpool}
\end{equation}
from which an affinity weight is computed for each group:
\begin{equation}
\alpha_g =
    \frac{
        \exp\bigl(\mathbf{f}^{g\top}_{\mathrm{SMM}} \mathbf{f}_{\max}\bigr)
    }{
        \sum_{g'=1}^{G}
        \exp\bigl(\mathbf{f}^{g'\top}_{\mathrm{SMM}} \mathbf{f}_{\max}\bigr)
    }.
\label{eq:affinity}
\end{equation}

A shared cross-attended context is aggregated:
\begin{equation}
\mathbf{f}_{\mathrm{cross}} =
    \sum_{g=1}^{G} \alpha_g\,\mathbf{f}^g_{\mathrm{SMM}}.
\label{eq:cross}
\end{equation}

Multi-head self-attention then refines each group vector by attending over all
$G$ group vectors, and the shared context is added:
\begin{equation}
\mathbf{f}^g_{\mathrm{CGF}} =
    \mathrm{MHA}\!\left(
    \mathbf{f}^g_{\mathrm{SMM}},\;
    \mathbf{F}_{\mathrm{SMM}},\;
    \mathbf{F}_{\mathrm{SMM}}
    \right)
    + \mathbf{f}_{\mathrm{cross}},
\quad \forall g \in \{1,\dots,G\}.
\label{eq:css_mha}
\end{equation}

A mean-pooled global token is derived from the CGF super-features:
\begin{equation}
\mathbf{f}_{\mathrm{global}} =
    \frac{1}{G}\sum_{g=1}^{G}\mathbf{f}^g_{\mathrm{CGF}}.
\label{eq:global}
\end{equation}

The CGF module thus provides two complementary token streams:
the $G$ group-level super-features
$\mathbf{F}_{\mathrm{CGF}} \in \mathbb{R}^{G \times d}$, encoding cross-group spatial
structure, and the single global token $\mathbf{f}_{\mathrm{global}} \in \mathbb{R}^d$,
summarizing the whole slide.

\subsection{Detached Group Memory (DGM)}
\label{sec:method:dgm}

Before the SMM group vectors enter the CGF module, an optional $K$-slot memory
bank $\mathcal{M}$ enriches each group vector by attending to previously processed
groups.
Groups are presented to the bank sequentially in the raster-scan order
established by \cref{eq:raster}.

For group $g$, a multi-head cross-attention read (with
$\mathbf{f}^g_{\mathrm{SMM}}$ as query and the filled bank slots as keys and values)
produces an attended context $\mathbf{f}^{g,\mathrm{attn}}_{\mathrm{SMM}}$.
A gated residual blends this context with the original representation:
\begin{align}
\boldsymbol{\gamma}_g &=
    \sigma\!\left(
    \mathbf{W}_{\mathrm{gate}}
    [\mathbf{f}^g_{\mathrm{SMM}};\,\mathbf{f}^{g,\mathrm{attn}}_{\mathrm{SMM}}]
    \right),
\label{eq:gate} \\
\mathbf{f}^{g*}_{\mathrm{SMM}} &=
    \boldsymbol{\gamma}_g \odot \mathbf{f}^{g,\mathrm{attn}}_{\mathrm{SMM}}
    + (1 - \boldsymbol{\gamma}_g) \odot \mathbf{f}^g_{\mathrm{SMM}},
\label{eq:dmb_gate}
\end{align}
where $\boldsymbol{\gamma}_g \in (0,1)^d$ and
$\mathbf{W}_{\mathrm{gate}} \in \mathbb{R}^{d \times 2d}$ are learned parameters.

Under the hypothesis that groups differ in diagnostic relevance, a lightweight
GroupHead MLP assigns a scalar score $\hat{y}_g \in [0,1]$ to each enriched
representation, intending to retain the most informative bank slots.
When the bank is full, the slot with the lowest score is replaced:
\begin{equation}
\mathcal{M} \leftarrow
\begin{cases}
\mathcal{M} \setminus \{\mathbf{f}^{g_e}_{\mathrm{SMM}}\}
\cup \{\mathbf{f}^{g*}_{\mathrm{SMM}}\}
    & \text{if } \hat{y}_g > \hat{y}_{g_e}, \\
\mathcal{M}
    & \text{otherwise.}
\end{cases}
\label{eq:dmb_write}
\end{equation}

The final bank state $\mathbf{F}_{\mathrm{dgm}} \in \mathbb{R}^{K \times d}$
is exposed to the language model as an additional token stream.
Bank contents are \emph{detached} from the computation graph during the read step:
without detachment, sequential processing of $G$ groups creates a $G$-step
gradient chain through the cross-attention, causing gradient-norm spikes and
training instability (\cref{app:formulation}).

\paragraph{Remark on the eviction mechanism}
\cref{sec:ablation:dgm} shows empirically that the GroupHead confidence scores
approximate a constant predictor (mean\,=\,0.511, s.d.\,=\,0.044 over
$63{,}520$ scored groups), and that swapping the trained eviction policy for
random, uniform, or FIFO policies changes VQA accuracy by at most $0.20$\,pp.
The DGM's contribution therefore derives from added token capacity and gated
residuals (\cref{eq:gate,eq:dmb_gate}) rather than from the eviction ranking.
This finding motivates re-naming the eviction mechanism as a gated memory-token
extension rather than a confidence-based eviction policy.

\subsection{Hierarchical Projector}
\label{sec:method:projector}

A single linear projection would conflate representations produced at different
stages of the aggregator.
Instead, four token streams are projected in parallel from the visual feature
dimension $d$ into the language model embedding dimension $D$ by dedicated
two-layer MLPs, each augmented with a learnable scale embedding:
\begin{align}
\mathbf{z}_{\mathrm{cgf}}   &=
    \mathrm{MLP}_{\mathrm{cgf}}(\mathbf{F}_{\mathrm{CGF}}) + \mathbf{e}_0,
\label{eq:proj_css} \\
\mathbf{z}_{\mathrm{smm}}   &=
    \mathrm{MLP}_{\mathrm{smm}}(\mathbf{F}^*_{\mathrm{SMM}}) + \mathbf{e}_1,
\label{eq:proj_imm} \\
\mathbf{z}_{\mathrm{glob}}  &=
    \mathrm{MLP}_{\mathrm{glob}}(\mathbf{f}_{\mathrm{global}}) + \mathbf{e}_2,
\label{eq:proj_glob} \\
\mathbf{z}_{\mathrm{dgm}}   &=
    \mathrm{MLP}_{\mathrm{dgm}}(\mathbf{F}_{\mathrm{dgm}}) + \mathbf{e}_3.
\label{eq:proj_dmb}
\end{align}

The four streams are concatenated into the full visual token sequence:
\begin{equation}
\mathbf{Z} = \bigl[\,
    \mathbf{z}_{\mathrm{cgf}} \mid
    \mathbf{z}_{\mathrm{smm}} \mid
    \mathbf{z}_{\mathrm{glob}} \mid
    \mathbf{z}_{\mathrm{dgm}}
\,\bigr] \in \mathbb{R}^{T \times D},
\label{eq:z_concat}
\end{equation}
where $T = 2G + 1 = 41$ without the DGM and $T = 2G + 1 + K = 49$ with the DGM
($G = 20$, $K = 8$).
In both cases $T \ll N$, compressing over $99\%$ of the original patches.
The visual tokens are inserted at the \texttt{<image>} position and processed by
the frozen Qwen2.5-7B-Instruct backbone \citep{qwen25}.

\subsection{Training Objective}
\label{sec:method:loss}

PathMambaVLM is trained in two sequential stages.

\paragraph{Stage 1: caption alignment}
The aggregator and projector are optimized on WSI-caption pairs, while the vision
encoder and LLM are frozen.
The objective is a composite of a generative term and a contrastive regularizer:
\begin{equation}
\mathcal{L} = \mathcal{L}_{\mathrm{gen}} + \lambda\,\mathcal{L}_{\mathrm{contrast}},
\label{eq:loss}
\end{equation}
with $\lambda = 0.1$.
The generative term is the standard causal cross-entropy over the $L$ target text
tokens:
\begin{equation}
\mathcal{L}_{\mathrm{gen}} =
    -\sum_{t=1}^{L}
    \log p_\theta(y_t \mid y_{<t},\,\mathbf{Z},\,\mathbf{Q}),
\label{eq:lgen}
\end{equation}
where $\mathbf{Q}$ denotes the prompt tokens and $y_{1:L}$ the target text.

The contrastive regularizer is an InfoNCE-style loss that prevents the CGF
super-features and the SMM group representations from collapsing into near-duplicates:
\begin{equation}
\mathcal{L}_{\mathrm{contrast}} =
    -\log\frac
        {\exp(\mathbf{q}^\top \mathbf{k}^+ / \tau)}
        {\sum_{j=1}^{G}\exp(\mathbf{q}^\top \mathbf{k}_j / \tau)},
\label{eq:lcontrast}
\end{equation}
where the query $\mathbf{q}$ is the $\ell_2$-normalized mean of the CGF
super-features $\mathbf{F}_{\mathrm{CGF}}$, the positive key $\mathbf{k}^+$ is
the \emph{least} similar (most complementary) $\ell_2$-normalized SMM group
summary among all $G$ candidates, the negatives $\mathbf{k}_j$ range over all
$G$ group summaries, and $\tau = 0.07$ is the softmax temperature.
Using the least-similar group as the positive target encourages the CGF
representation to integrate information from under-attended tissue regions.
A most-similar positive would instead reinforce the dominant group at every
step, causing the $G$ super-features to collapse toward a single morphological mode.

\paragraph{Stage 2: VQA fine-tuning}
LoRA \citep{hu2022lora} adapters ($r = 128$, $\alpha = 256$, dropout\,=\,0.05)
are inserted into all linear layers of the LLM, and the aggregator, projector,
and LoRA weights are optimized jointly on instruction-following data.
The rank $r = 128$ matches the LoRA configuration used in SlideChat
\citep{chen2025slidechat} to maintain comparability.
LoRA adapters represent approximately $0.75\%$ of total model parameters.
The objective reduces to $\mathcal{L}_{\mathrm{gen}}$ alone ($\lambda = 0$), as
the contrastive term destabilizes VQA convergence.

\section{Experimental Setup}
\label{sec:experiments}

\subsection{Datasets}
\label{sec:exp:datasets}

Four evaluation surfaces are used, covering in-domain, out-of-domain, fully
external, and contamination-controlled settings.

\paragraph{SlideBench-VQA (TCGA)}
The in-domain benchmark from SlideChat \citep{chen2025slidechat} covers WSIs from
30 tumor types across three task categories: Microscopy, Diagnosis, and Clinical.
Following \citet{chen2025slidechat} and \citet{huang2026act}, models are trained on
the full 30-tumor training split and evaluated on a 10-tumor test subset to allow
fair comparison against published baselines.

\paragraph{SlideBench-VQA (BCNB)}
An out-of-domain benchmark evaluating early breast cancer understanding
\citep{chen2025slidechat} across seven sub-tasks: tumor detection, ER/PR/HER2
receptor status, HER2 expression, molecular subtype, and histological grading.
No BCNB data is used during training, so this benchmark measures distributional
generalization.

\paragraph{SlideBench-VQA (CPTAC)}
A fully external benchmark consisting of 240 multiple-choice questions from four
non-TCGA cohorts of the Clinical Proteomic Tumor Analysis Consortium: CM, LSCC,
LUAD, and UCEC \citep{chen2025slidechat}.
CPTAC WSIs are retrieved from the NCI Imaging Data Commons as DICOM-WSI format
and tiled with the same deepzoom pipeline as TCGA.

\paragraph{\texorpdfstring{WsiVQA$^{\star}$}{WsiVQA*} (patient-disjoint)}
WSI-VQA \citep{chen2024wsivqa} is a BRCA-only MCQ benchmark drawn from TCGA.
Inspection reveals that $80.2\%$ of its test patients (69 of 86) appear in the
SlideInstruct training set.
We construct a patient-disjoint subset WsiVQA$^{\star}$ retaining 17 patients
and 79 MCQ questions, providing a contamination-controlled evaluation surface.

\subsection{Evaluation Metrics}
\label{sec:exp:metrics}

We adopt the same evaluation protocol as SlideChat \citep{chen2025slidechat} and
HistoSelect \citep{huang2026act} to ensure fair comparison with published baselines.
For VQA tasks, each question is a multiple-choice item with options A to D.
Accuracy is the percentage of questions for which the model selects the correct option.
For caption generation, we report BLEU-1, BLEU-4, and ROUGE-L.

\subsection{Implementation Details}
\label{sec:exp:impl}

\paragraph{Backbone}
Qwen2.5-7B-Instruct \citep{qwen25} is used as the LLM backbone.
It is frozen in Stage 1 and adapted via LoRA in Stage 2.
Patch features are extracted by CONCH \citep{lu2024conch} ($512$-d, $224\times224$
crops at $20\times$ magnification). Tissue-background removal uses CLAM
\citep{Lu2021}.

\paragraph{Architecture}
The default configuration uses $G = 20$ groups and $L = 4$ BiMamba layers with a
mask ratio of $m_r = 0.1$ and feature-based K-Means grouping (seed 42), with a
maximum budget of $N = 40{,}960$ patches per WSI.
The base variant PathMambaVLM produces $2G{+}1 = 41$ visual tokens, and the
memory-extended variant PathMambaVLM+DGM adds a $K = 8$-slot detached group memory
to produce $2G{+}1{+}K = 49$ tokens.

\paragraph{Stage 1}
The aggregator and projector are trained for 3 epochs on 4{,}181 TCGA
slide-caption pairs from SlideInstruct \citep{chen2025slidechat} under a cosine
learning-rate schedule with peak $3\times10^{-4}$ and effective batch size 8.
Training runs on a single A100-40\,GB GPU for approximately 3 hours.

\paragraph{Stage 2}
The model is fine-tuned for 1 epoch on $175{,}734$ instruction-following pairs
with LoRA adapters of rank $r = 128$, scaling factor $\alpha = 256$, and dropout
$0.05$ applied to all linear layers.
Optimization uses a cosine schedule with peak learning rate $2\times10^{-5}$,
together with DeepSpeed ZeRO-2 \citep{rajbhandari2020zero} and FlashAttention-2
\citep{dao2023flashattention2}.
Training runs on $2\times$A100-40\,GB GPUs with per-device batch size 1 and
gradient accumulation 4, for approximately 32 hours.

\paragraph{Loss hyperparameters}
In Stage 1 we set $\lambda = 0.1$ and $\tau = 0.07$, and in Stage 2 the
contrastive term is disabled with $\lambda = 0$.
Enabling $\lambda > 0$ during Stage 2 causes the training loss to oscillate
rather than converge, so the contrastive term is used only in Stage 1.

\subsection{Baselines}
\label{sec:exp:baselines}

Comparisons are drawn from two families.
The patch-level MLLM family includes GPT-4o \citep{gpt4o}, LLaVA-Med
\citep{li2023llavamedNeurIPS}, Quilt-LLaVA \citep{seyfioglu2024quiltcvpr}, and
MedDr \citep{he2024meddr}.
The slide-level VLM family includes SlideChat \citep{chen2025slidechat},
TCP-LLaVA \citep{lyu2025efficient}, and HistoSelect \citep{huang2026act}.
Category-level TCGA baselines are sourced from HistoSelect, and BCNB baselines
are sourced from SlideChat.
MLLM-HSWI \citep{Alawode_2026_CVPR} is a concurrent work whose model weights are
not publicly available and is therefore omitted from quantitative comparison.

A training-data confound applies: HistoSelect trains on SlideInstruct and
WSI-LLaVA combined, whereas PathMambaVLM trains on SlideInstruct only.

\section{Results}
\label{sec:results}

\subsection{Alignment Score}
\label{sec:results:stage1}

\begin{table}[t]
\centering
\resizebox{\columnwidth}{!}{%
\begin{tabular}{llccccc}
\toprule
Method & Input & BLEU-1 & BLEU-2 & BLEU-3 & BLEU-4 & ROUGE-L \\
\midrule
GPT-4o (patch)      & Patch & 0.16 & 0.03 & 0.01 & 0.01 & 0.13 \\
GPT-4o (slide)      & Slide & 0.10 & 0.03 & 0.01 & 0.01 & 0.11 \\
Quilt-LLaVA (patch) & Patch & 0.30 & 0.19 & 0.11 & 0.05 & 0.18 \\
Quilt-LLaVA (slide) & Slide & 0.23 & 0.09 & 0.04 & 0.01 & 0.16 \\
MI-Gen              & Slide & 0.37 & \textbf{0.24} & \textbf{0.15} & \textbf{0.10} & 0.25 \\
SlideChat           & Slide & 0.37 & 0.21 & 0.12 & 0.08 & 0.24 \\
\midrule
PathMambaVLM        & Slide & \textbf{0.40} & 0.23 & 0.13 & 0.08 & 0.30 \\
PathMambaVLM+DGM    & Slide & 0.39 & 0.23 & 0.14 & 0.09 & \textbf{0.32} \\
\bottomrule
\end{tabular}}
\caption{Caption generation on SlideBench-Caption-TCGA ($N = 1{,}547$).
All baseline numbers reproduced from \citet{chen2025slidechat}.
MI-Gen is included as reported in that benchmark without an independent citation.
\textbf{Bold}: best per column.}
\label{tab:stage1}
\end{table}

\cref{tab:stage1} reports caption generation quality on SlideBench-Caption-TCGA.
PathMambaVLM achieves BLEU-1 of $0.40$ and PathMambaVLM+DGM achieves
ROUGE-L of $0.32$, both exceeding SlideChat ($0.37$ BLEU-1, $0.24$ ROUGE-L).
The memory extension does not materially change BLEU-4 at this stage.
Gains on longer $n$-gram metrics (BLEU-2 to BLEU-4) are modest, suggesting that
the fixed-token prefix captures slide-level semantic content for caption generation
but that longer $n$-gram precision is constrained by the fixed budget of 41 tokens.

\subsection{Results on TCGA}
\label{sec:results:tcga}

Following Stage 1 alignment, the model is fine-tuned with LoRA \citep{hu2022lora} in Stage 2 on
TCGA slide-instruction pairs and evaluated on the SlideBench-VQA (TCGA) test set.

\begin{table*}[t]
\centering
\resizebox{\textwidth}{!}{%
\begin{tabular}{llcccccccc}
\toprule
 & & \multicolumn{4}{c}{SlideBench-VQA (TCGA)} &
   SlideBench-VQA &
   SlideBench-VQA &
   WsiVQA$^{\star}$ \\
\cmidrule(lr){3-6}
Method & Input & Microscopy & Diagnosis & Clinical & Overall &
  (BCNB) & (CPTAC) & (patient-disjoint) \\
\midrule
\multicolumn{9}{l}{\emph{Patch-level MLLM}} \\
GPT-4o                     & Patch & 62.89 & 46.69 & 66.77 & 57.91 & 41.43 & 33.0  & 30.41 \\
MedDr                      & Patch & 73.30 & 57.78 & 74.25 & 67.70 & 33.67 & 35.8  & 54.36 \\
LLaVA-Med                  & Patch & 47.34 & 32.78 & 47.96 & 42.00 & 30.10 & 18.3  & 26.31 \\
Quilt-LLaVA                & Patch & 57.76 & 35.96 & 53.07 & 48.07 & 32.19 & 17.0  & 44.43 \\
\midrule
\multicolumn{9}{l}{\emph{Slide-level VLM}} \\
SlideChat                  & Slide & \underline{83.15} & 71.36 & 75.33 & 74.71 & 53.59 & \textbf{51.7} & 60.18 \\
HistoSelect$^\dagger$       & Slide & \textbf{84.62}    & 73.09 & \underline{77.30} & 76.39 & -- & -- & -- \\
\midrule
PathMambaVLM               & Slide & 82.35 & \underline{74.75} & 75.25 & \underline{76.77} & \textbf{55.86} & 43.3 & \textbf{69.75} \\
PathMambaVLM+DGM           & Slide & 81.84 & \textbf{76.55}    & \textbf{78.22} & \textbf{78.05} & \underline{54.00} & \underline{51.2} & \underline{68.35} \\
\bottomrule
\end{tabular}}
\caption{VQA accuracy (\%) across four evaluation surfaces, with baseline results reported from the respective source papers. \textbf{Bold}: best. \underline{Underline}: second best.}
\label{tab:results_main}
\end{table*}

On TCGA, PathMambaVLM+DGM achieves $78.05\%$ Overall at $N = 40{,}960$,
surpassing SlideChat ($74.71\%$) by $3.34$\,pp and HistoSelect$^\dagger$ by $1.66$\,pp,
with over $4\times$ lower LLM-side FLOPs ($32.72$\,T total for PathMambaVLM+DGM vs.\
an estimated $133.3$\,T LLM-side for SlideChat, \cref{tab:flops}).
Per-category, the DGM variant leads on Diagnosis ($76.55\%$) and
Clinical ($78.22\%$), while Microscopy ($81.84\%$) trails HistoSelect by $2.78$\,pp.

TC-SSA~\citep{chen2026tc}, the most directly comparable token-compression method,
is omitted from \cref{tab:results_main} because model weights were not publicly available at the time of evaluation.

\subsection{Results on BCNB and CPTAC}
\label{sec:results:ood}

BCNB and CPTAC are out-of-domain benchmarks: no data from either cohort is used
during training, so these results measure distributional generalization.
On BCNB, PathMambaVLM (base) achieves $55.86\%$ AVG, with PathMambaVLM+DGM
at $54.00\%$ and SlideChat at $53.59\%$.
The base model marginally outperforms the memory-extended variant, consistent with
the hypothesis that the DGM provides less benefit under distribution shift
(discussed in \cref{sec:discussion:ood}).
Per-task results (\cref{tab:bcnb_pertask}) show PathMambaVLM variants leading on
five of seven sub-tasks, with Histological Grading showing the most pronounced
advantage ($49.24\%$ vs.\ SlideChat's $23.11\%$).
Tumor detection is the specific failure mode ($70.60\%$ vs.\ $90.17\%$),
analyzed further in \cref{sec:discussion:focal}.

\begin{table}[t]
\centering
\resizebox{\columnwidth}{!}{%
\begin{tabular}{lcccccccc}
\toprule
Method & Tumor & ER & PR & HER2 & HER2 Expr. & Mol.\ Sub. & Hist.\ Gr. & AVG \\
\midrule
GPT-4o (patch)   & 34.69 & 77.50 & 63.51 & 36.95 & 23.95 & 23.15 & 28.63 & 41.43 \\
MedDr (patch)    & 45.46 & 23.53 & 25.99 & 71.81 & 22.73 & 15.49 & 30.28 & 33.67 \\
LLaVA-Med (patch)& 23.95 & 36.62 & 40.19 & 50.76 & 23.72 & 15.05 & 18.99 & 30.10 \\
SlideChat (slide)& \textbf{90.17} & 78.54 & \textbf{68.81} & 71.93 & \underline{25.05} & 17.49 & 23.11 & 53.59 \\
\midrule
PathMambaVLM+DGM & 68.05 & \textbf{81.00} & 63.23 & \underline{72.68} & 24.01 & \textbf{25.61} & \underline{43.41} & \underline{54.00} \\
PathMambaVLM     & \underline{70.60} & \underline{80.34} & \underline{65.97} & \textbf{72.78} & \textbf{27.88} & \underline{24.20} & \textbf{49.24} & \textbf{55.86} \\
\bottomrule
\end{tabular}}
\caption{Per-task VQA accuracy (\%) on SlideBench-VQA (BCNB).
AVG is the unweighted mean of seven sub-tasks.
\textbf{Bold}: best. \underline{Underline}: second best.}
\label{tab:bcnb_pertask}
\end{table}

On the external CPTAC cohort, PathMambaVLM+DGM overall ($51.2\%$) is
numerically comparable to SlideChat ($51.7\%$), while the base model ($43.3\%$)
is substantially below.
Per-cohort results (\cref{tab:cptac_full}) reveal that the base model leads
on CM ($65.0\%$ vs.\ $48.7\%$) and ties on LUAD, but regresses severely on
UCEC ($35.0\%$ for the base and $26.5\%$ for +DGM, vs.\ $48.2\%$ for SlideChat).
Patch-level baselines PathChat \citep{lu2024pathchat} and UNI \citep{chen2024uni}
are designed for tile-level tasks and do not report slide-level VQA results on
these benchmarks, confirming that slide-level aggregation is a prerequisite for
this evaluation regime.
On WsiVQA$^{\star}$, PathMambaVLM achieves $69.75\%$ ($95\%$ CI $[59.5, 79.8]$, $N{=}79$).
The SlideChat value ($60.18\%$) is as reported in the source paper.

\subsection{Computational Efficiency}
\label{sec:results:efficiency}

\begin{table}[t]
\centering
\resizebox{\columnwidth}{!}{%
\begin{tabular}{lcccc}
\toprule
Variant & Aggregator & Projector & LLM & Total \\
\midrule
SlideChat & -- & -- & 133.30\,T & 133.30\,T \\
\midrule
PathMambaVLM ($L = 2$)    & 96.33\,G  & 3.26\,G & 32.52\,T & 32.62\,T \\
PathMambaVLM+DGM ($L = 2$)& 129.21\,G & 4.35\,G & 32.52\,T & 32.65\,T \\
PathMambaVLM ($L = 4$)    & 169.03\,G & 3.26\,G & 32.52\,T & 32.69\,T \\
PathMambaVLM+DGM ($L = 4$)& 201.92\,G & 4.35\,G & 32.52\,T & 32.72\,T \\
\bottomrule
\end{tabular}}
\caption{Inference FLOPs per WSI at $N = 40{,}960$.
SlideChat cost measured on the LLM side per \citet{chen2026tc}.
PathMambaVLM cost is total (LLM contributes $> 99\%$).
The comparison is at different patch budgets and potentially different hardware
and precision settings and is therefore an approximation.}
\label{tab:flops}
\end{table}

Because the visual prefix is fixed at $T \in \{41, 49\}$ tokens regardless of
$N$, the aggregator contributes less than $0.5\%$ of total FLOPs at any patch
budget.
PathMambaVLM (base, $L{=}4$) requires $32.69$\,T FLOPs in total. The
memory-extended variant adds $<0.1$\,T overhead for $32.72$\,T total,
both exceeding $4\times$ reduction vs.\ the estimated $133.3$\,T LLM-side
FLOPs for SlideChat (\cref{tab:flops}).
Peak GPU memory stays below $7$\,GB across all patch budgets tested, while
SlideChat exceeds $22$\,GB and fails to complete inference at $N = 40{,}960$.
\begin{figure*}[t]
    \centering
    \includegraphics[width=\textwidth]{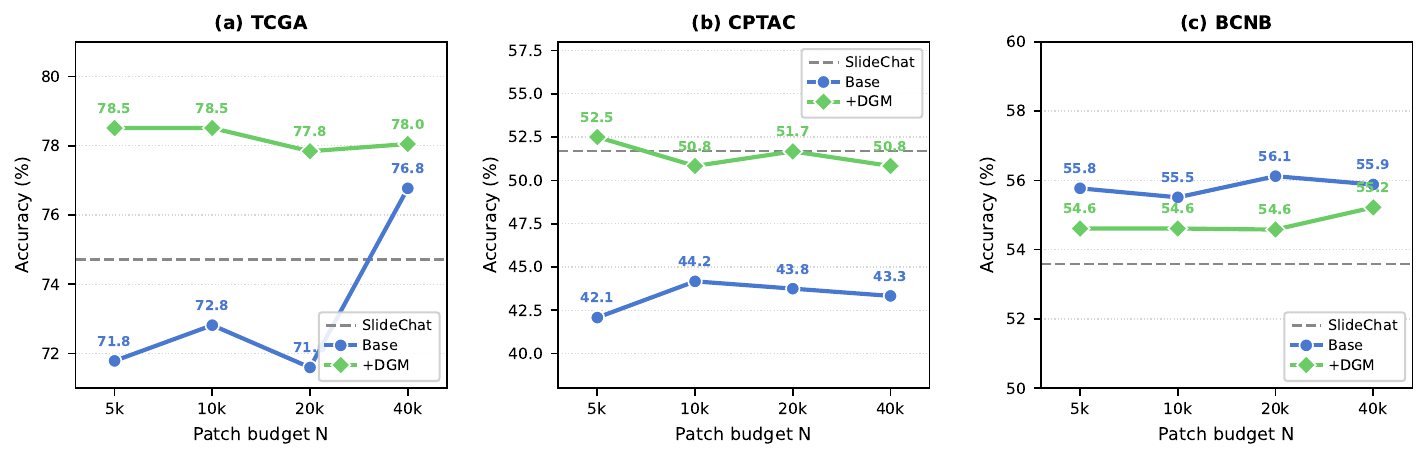}
    \caption{Accuracy vs.\ patch budget $N\in\{5\text{k},10\text{k},20\text{k},40\text{k}\}$ on TCGA \textbf{(a)}, CPTAC \textbf{(b)}, and BCNB \textbf{(c)}. In-domain TCGA accuracy rises with $N$ for the base model, while OOD accuracy on CPTAC and BCNB remains flat across all budgets, showing that generalization is governed by learned representations rather than patch count.}
    \label{fig:n_sweep}
\end{figure*}

\begin{figure*}[t]
    \centering
    \includegraphics[width=0.88\textwidth]{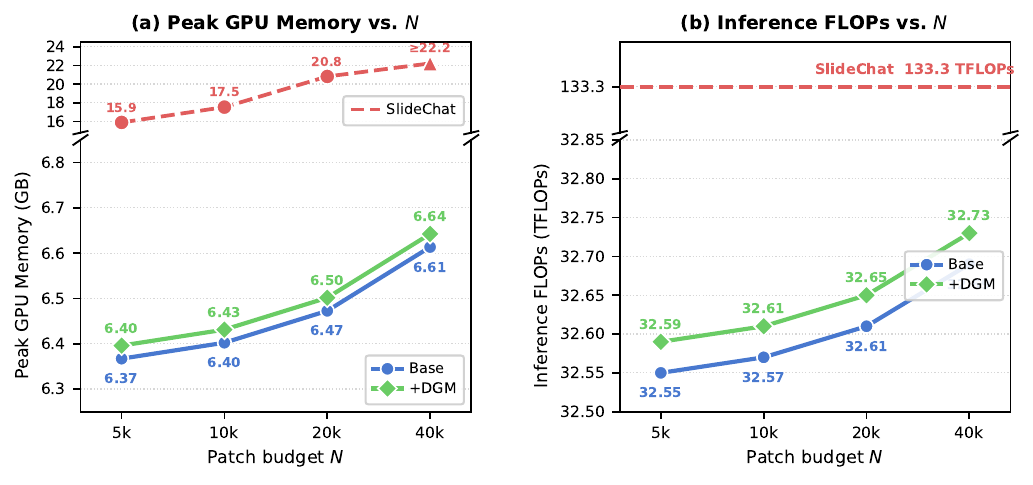}
    \caption{Computational cost vs.\ patch budget $N\in\{5\text{k},10\text{k},20\text{k},40\text{k}\}$. \textbf{(a)} Peak GPU memory. \textbf{(b)} Inference FLOPs. PathMambaVLM memory and FLOPs remain nearly flat as $N$ grows, while SlideChat exceeds $22$\,GB and fails at $N{=}40{,}960$.}
    \label{fig:eff_tradeoff}
\end{figure*}

Accuracy as a function of patch budget $N \in \{5{,}120, 10{,}240, 20{,}480,
40{,}960\}$ shows the base model rising monotonically with $N$ on TCGA
($+3.95$\,pp from $72.82\%$ to $76.77\%$), while OOD accuracy on CPTAC and
BCNB remains flat across the full $8\times$ budget range (BCNB: $55.8 \pm 0.3\%$
across budgets).

\section{Ablation Study}
\label{sec:ablation}

\subsection{Grouping Strategy}
\label{sec:ablation:grouping}

\begin{table}[t]
\centering
\resizebox{\columnwidth}{!}{%
\begin{tabular}{llcc}
\toprule
Variant & Grouping & TCGA acc & BCNB acc \\
\midrule
PathMambaVLM     & Feature    & \textbf{76.77} & 55.86 \\
PathMambaVLM     & Coordinate & 75.71          & \textbf{56.96} \\
\midrule
PathMambaVLM+DGM & Feature    & \textbf{78.05} & \underline{54.00} \\
PathMambaVLM+DGM & Coordinate & 76.91          & \textbf{56.89} \\
\bottomrule
\end{tabular}}
\caption{Grouping modality comparison on TCGA and BCNB accuracy (\%).
BCNB accuracy is the question-weighted overall. The unweighted per-task mean in
\cref{tab:bcnb_pertask} may differ slightly.}
\label{tab:abl_kmeans}
\end{table}

Feature-based grouping delivers higher in-domain TCGA accuracy ($76.77\%$ base,
$78.05\%$ with DGM), while coordinate-based grouping shows better out-of-domain
transfer to BCNB, exceeding feature grouping by approximately $1.0$\,pp in the
base configuration and $2.70$\,pp with DGM (\cref{tab:abl_kmeans}).
Feature-based clusters organize patches by tissue morphology, which may overfit
the in-domain TCGA morphological vocabulary. Coordinate clusters capture purely
spatial anatomy and transfer more robustly to unseen cohorts.

\subsection{Number of Groups \texorpdfstring{$G$}{G}}
\label{sec:ablation:G}

\begin{table}[t]
\centering
\begin{tabular}{lcccc}
\toprule
Groups $G$ & 10 & 20 & 30 & 48 \\
\midrule
BLEU-1     & 0.3797 & \textbf{0.3922} & 0.2911 & 0.2146 \\
\bottomrule
\end{tabular}
\caption{Stage 1 BLEU-1 vs.\ number of groups $G$ (feature grouping).
\textbf{Bold}: default.}
\label{tab:abl_groups}
\end{table}

Caption generation peaks around $G = 10$--$20$ and degrades sharply for
$G = 30$ ($0.2911$) and $G = 48$ ($0.2146$), as shown in \cref{tab:abl_groups}.
Increasing $G$ simultaneously increases the token count and reduces average group, fragmenting contiguous tissue structures into overly sparse clusters whose
representative power is diminished.

\subsection{SMM Depth \texorpdfstring{$L$}{L}}
\label{sec:ablation:L}

\begin{table}[t]
\centering
\begin{tabular}{lccc}
\toprule
Layers & $L = 2$ & $L = 4$ & $L = 8$ \\
\midrule
BLEU-1 & 0.3885 & \textbf{0.3922} & 0.3885 \\
\bottomrule
\end{tabular}
\caption{Stage 1 BLEU-1 vs.\ BiMamba depth $L$.
\textbf{Bold}: default.}
\label{tab:abl_layers}
\end{table}

Varying $L \in \{2, 4, 8\}$ produces minimal variation (\cref{tab:abl_layers}).
Two and eight layers perform identically ($0.3885$), while four layers provides a
marginal peak ($0.3922$).
The near-plateau suggests that one pre-masking BiMamba pass and one post-masking
pass are sufficient for intra-group contextualization.

\subsection{Mask Ratio}
\label{sec:ablation:mask}

\begin{table}[t]
\centering
\begin{tabular}{lccc}
\toprule
$m_r$ & 0.05 & 0.10 & 0.50 \\
\midrule
ROUGE-1 & \textbf{0.4425} & 0.4352 & 0.3847 \\
ROUGE-L & \textbf{0.2441} & 0.2435 & 0.2135 \\
\bottomrule
\end{tabular}
\caption{Stage 1 ROUGE vs.\ mask ratio $m_r$ on SlideBench-Caption-TCGA
($N=1{,}547$). \textbf{Bold}: best.}
\label{tab:abl_mask}
\end{table}

The mask ratio $m_r$ controls the fraction of patches dropped within each group
before the second BiMamba pass (\cref{sec:method:smm}).
\cref{tab:abl_mask} shows Stage~1 ROUGE across $m_r \in \{0.05, 0.10, 0.50\}$.
The differences between $m_r = 0.05$ and $m_r = 0.10$ are negligible
($\Delta$ROUGE-L $= 0.0006$), while $m_r = 0.50$ degrades performance noticeably
($\Delta$ROUGE-L $= 0.030$ vs.\ $m_r = 0.05$), indicating that aggressive masking
harms intra-group contextualization.
We adopt $m_r = 0.10$ as the default.

Sensitivity to $m_r$ in Stage-2 VQA fine-tuning was not ablated owing to compute
constraints. Whether the optimal mask ratio changes under the VQA objective
remains uncharacterized.

\subsection{Patch Budget}
\label{sec:ablation:budget}

\begin{table}[t]
\centering
\begin{tabular}{lcc}
\toprule
Max patches & 10{,}240 & 40{,}960 \\
\midrule
TCGA acc & 72.82 & \textbf{76.77} \\
\bottomrule
\end{tabular}
\caption{Stage 2 TCGA accuracy (\%) vs.\ maximum patch budget (feature grouping,
base model).
\textbf{Bold}: default.}
\label{tab:abl_patches}
\end{table}

Expanding the patch budget from $N = 10{,}240$ to $N = 40{,}960$ yields a
$3.95$\,pp accuracy increase for the base model on TCGA (\cref{tab:abl_patches}).
Because the visual prefix size is constant, this gain is attributable to the
aggregator extracting more diagnostic signal from a larger tissue sample.

\subsection{DGM Component Isolation}
\label{sec:ablation:dgm}

\paragraph{Group occlusion}
Dropping three of twenty groups ranked by $L_2$-norm reduces TCGA accuracy by
$0.93$\,pp (top-3) and $0.73$\,pp (bottom-3), while dropping three at random
leaves accuracy unchanged (\cref{tab:abl_occlusion}).
The $L_2$-norm heuristic does not reliably rank groups by diagnostic importance,
and diagnostic signal is distributed across many groups rather than concentrated.

\begin{table}[t]
\centering
\begin{tabular}{lcc}
\toprule
Strategy & Acc & $\Delta$ \\
\midrule
Baseline (all 20 groups) & \textbf{76.77} & -- \\
Drop top-3 ($L_2$)       & 75.84 & $-0.93$ \\
Drop random-3            & \textbf{76.77} & $\phantom{-}0.00$ \\
Drop bottom-3 ($L_2$)    & 76.04 & $-0.73$ \\
\bottomrule
\end{tabular}
\caption{Group occlusion on TCGA accuracy (\%).
Three of 20 groups dropped at inference, ranked by $L_2$-norm.
$\Delta$: vs.\ unoccluded base model.}
\label{tab:abl_occlusion}
\end{table}

\paragraph{GroupHead confidence distribution}
GroupHead scores recorded over $63{,}520$ groups show mean $0.511$,
s.d.\ $0.044$, range $[0.33, 0.66]$ (\cref{tab:abl_confidence}).
The residual variance is uncorrelated with group size ($r = {+}0.05$).
The GroupHead approximates a constant predictor at $0.5$.

\begin{table}[t]
\centering
\resizebox{\columnwidth}{!}{%
\begin{tabular}{llccc}
\toprule
Model & Score source & $\mu$ & $\sigma$ & $r$(size) \\
\midrule
PathMambaVLM+DGM & GroupHead    & 0.511 & 0.044 & $+0.05$ \\
PathMambaVLM     & $L_2$ proxy  & 0.667 & 0.303 & $-0.02$ \\
\bottomrule
\end{tabular}}
\caption{GroupHead confidence statistics over $63{,}520$ group scores.
$r$: Pearson correlation between group size and score.}
\label{tab:abl_confidence}
\end{table}

\paragraph{Eviction policy sensitivity}
Swapping the trained confidence eviction policy for random (5-seed average),
uniform round-robin, inverse, or FIFO shifts TCGA accuracy by at most $0.20$\,pp
(\cref{tab:abl_evict}), confirming that the DGM's benefit derives from added token
capacity and gated residuals (\cref{eq:gate,eq:dmb_gate}) rather than the learned
ranking.

\begin{table}[t]
\centering
{\small
\begin{tabular}{lcc}
\toprule
Policy & Acc & $\Delta$ \\
\midrule
(no DGM, base)         & 76.77 & -- \\
\midrule
confidence (trained)   & \textbf{78.05} & -- \\
random (5-seed avg)    & 78.02 & $-0.03$ \\
uniform (round-robin)  & \textbf{78.05} & $\phantom{-}0.00$ \\
inverse                & 77.92 & $-0.13$ \\
FIFO                   & 77.85 & $-0.20$ \\
\bottomrule
\end{tabular}}
\caption{DGM eviction policy on TCGA accuracy (\%).
$\Delta$: vs.\ trained confidence policy.}
\label{tab:abl_evict}
\end{table}

\section{Discussion}
\label{sec:discussion}

\subsection{When DGM Helps vs.\ Hurts: the OOD Generalization Gap}
\label{sec:discussion:ood}

On in-domain TCGA, PathMambaVLM+DGM consistently outperforms the base model
($78.05\%$ vs.\ $76.77\%$, $+1.28$\,pp).
On out-of-domain BCNB the relationship reverses: the base model achieves $55.86\%$
against the DGM variant's $54.00\%$ ($-1.86$\,pp), and the same reversal holds
when coordinate grouping is applied (\cref{tab:abl_kmeans}).
On the external CPTAC benchmark the two variants differ markedly by sub-cohort.
Overall, the memory-extended variant ties SlideChat ($51.2\%$ vs.\ $51.7\%$),
but the base model outperforms +DGM on UCEC ($35.0\%$ vs.\ $26.5\%$), and both
trail SlideChat substantially on that sub-cohort ($48.2\%$).

The pattern is consistent with an interpretation that the $K$ additional DGM
tokens provide useful capacity for in-domain recognition tasks where the TCGA
morphological vocabulary is familiar, but add noise under distributional shift to
cohorts with different staining protocols, scanner hardware, and tissue preparation.
Two mechanisms may contribute.
First, the gating function (\cref{eq:gate}) is trained on TCGA morphologies and
may produce miscalibrated weights for OOD tissue appearances, allowing irrelevant
context to bleed into the enriched group representations.
Second, the GroupHead's near-uniform confidence scores (\cref{tab:abl_confidence})
mean that bank writes are approximately random, so the memory contains a random
sample of the slide's group vectors rather than a diagnostically prioritized subset.
Under distribution shift, contamination from randomly retained groups may outweigh
the benefit of additional token capacity.

These observations suggest that the DGM should be treated as an in-domain
performance enhancement rather than a universal architectural addition.
For deployment in cohorts beyond the TCGA training distribution, the base 41-token
variant is likely preferable.
A training protocol that explicitly regularizes the gating function for
distributional robustness, or that trains the DGM on multi-cohort data, is a
natural direction for future work.

\subsection{Failure Analysis: UCEC and Sparse Focal Tasks}
\label{sec:discussion:focal}

Two consistent failure modes are identified.

\paragraph{UCEC OOD regression}
PathMambaVLM+DGM achieves $26.5\%$ in the UCEC sub-cohort of CPTAC
vs.\ $48.2\%$ for SlideChat (\cref{tab:cptac_full}).
UCEC (uterine endometrial carcinoma) exhibits a range of morphological sub-types
including endometrioid, serous, and clear-cell variants with distinct glandular
architectures that differ substantially from the TCGA-UCEC training distribution.
The fixed spatial grouping aggregates over the entire slide without conditioning
on tissue sub-region semantics, so regionally concentrated diagnostic features
may be diluted across groups.
The CPTAC UCEC slides were retrieved from a scanner and staining protocol
different from TCGA, introducing an additional domain gap beyond tissue morphology alone.
The combined effect of morphological sub-type shift and acquisition gap is
consistent with the large accuracy regression observed on CPTAC UCEC.
Coordinate-based grouping recovers some accuracy in BCNB in OOD settings
(\cref{tab:abl_kmeans}) and may similarly recover UCEC accuracy, but this
experiment was not performed and remains an open ablation.

\paragraph{Tumor detection deficit on BCNB}
PathMambaVLM scores $70.60\%$ on the BCNB Tumor detection sub-task vs.\ SlideChat's
$90.17\%$, a gap of $19.57$\,pp (\cref{tab:bcnb_pertask}).
Tumor detection in early breast cancer requires localizing a diagnostically relevant
focus that may occupy only a small fraction of the slide area.
The fixed $G = 20$ spatial grouping allocates tokens uniformly across the slide.
The groups containing tumor focus receive the same token budget as the groups
containing normal stroma.
Because the aggregator compresses each group independently before CGF sees the
inter-group context, the question does not influence which patches are retained
by the SMM masking step (\cref{eq:scores}).
This question-agnostic compression is structurally unable to preferentially route
diagnostic tokens toward rare focal findings.
Methods such as TCP-LLaVA \citep{lyu2025efficient} and HistoSelect
\citep{huang2026act} condition patch selection on the clinical question, which
directly addresses this limitation.
Integrating question-conditioned routing into the SMM masking step (replacing
the question-agnostic scoring head in \cref{eq:scores} with a question-aware
variant) is the most direct path to closing the tumor detection gap while
preserving the fixed-prefix constraint.
More broadly, the same 41-token prefix is used regardless of the clinical
question, which limits performance on any sparse focal task where relevant tissue
occupies only a small fraction of the slide.

\subsection{Clinical Deployment Considerations}
\label{sec:discussion:clinical}

The fixed 41-token prefix enables inference on a single A100-40\,GB GPU with
peak memory below $7$\,GB, but the reported accuracy figures pertain only to the
benchmarks evaluated here.
The $19.6$\,pp tumor-detection deficit in BCNB (\cref{tab:bcnb_pertask}) indicates
that the current model is unsuitable for cancer-detection screening without
question-conditioned routing (\cref{sec:discussion:focal}).
Generalization to other tumor types, scanner hardware, or staining protocols is not established.
The model produces free-text answers without calibrated confidence estimates,
and the near-uniform GroupHead confidence distribution (\cref{tab:abl_confidence})
 does not provide a meaningful slide-level uncertainty signal.
Prospective validation, subgroup analysis, and regulatory clearance are required
before any clinical translation.

The fixed-budget compression principle extends beyond WSI analysis.
Analogous computational challenges arise in long 3D medical imaging sequences
(CT and MRI volumes), surgical video for endoscopy, and high-resolution
remote-sensing imagery, where token counts similarly exceed the capacity of
a generative LLM context.
Applying spatial grouping and fixed-prefix encoding to 3D volumetric patch
sequences or temporally ordered video frames is a natural extension of the
approach presented here.

\section{Conclusion}
\label{sec:conclusion}

We presented PathMambaVLM, a Mamba-based encoder that compresses an arbitrary
number of WSI patch embeddings into a fixed 41-token visual prefix, decoupling
LLM inference cost from slide size.
In SlideBench-VQA (TCGA), the model achieves overall accuracy $78.05\%$ in 
$N{=}40{,}960$ patches with FLOPs on the LLM-side of more $4\times$ lower than existing
slide-level VLMs.
In out-of-domain BCNB, it achieves $55.86\%$ AVG without any in-domain training data.
These results demonstrate that a fixed-length visual prefix is a viable and
compute-efficient approach to slide-level vision-language modeling.

\section*{AI Disclosure}
This paper was produced with the assistance of AI-based research tools,
including AI-powered literature search, evidence synthesis, and manuscript
drafting support.
All quantitative findings were verified against cited sources and original
experimental outputs.
Human oversight was applied throughout.

\section*{CRediT Authorship Contribution Statement}
\textbf{Tien Dang}: Conceptualization, Methodology, Data curation, Software, Formal analysis, Investigation, Writing -- original draft.
\textbf{Truong-Son Hy}: Supervision, Conceptualization, Methodology, Writing -- review and
editing, Funding acquisition.

\section*{Declaration of Competing Interest}
The authors declare that they have no known competing financial interests or
personal relationships that could have appeared to influence the work reported in
this paper.

\section*{Data Availability}
SlideBench-VQA (TCGA and CPTAC) is publicly available from SlideChat
\citep{chen2025slidechat}.
BCNB is available at \url{https://github.com/bupt-ai-cz/BCNB}.
WSI-VQA is available from \citet{chen2024wsivqa}.
TCGA WSIs are retrieved from the GDC Data Portal (\url{https://portal.gdc.cancer.gov}).
CPTAC WSIs are retrieved from the NCI Imaging Data Commons.
Code and model weights will be released upon acceptance.

\section*{Acknowledgements}
The authors thank the UAB Research Computing team at the University of Alabama at Birmingham for providing access to the Cheaha high-performance computing cluster, on which the experiments in this work were carried out.

\bibliography{main}

@String(CVPR= {IEEE Conf. Comput. Vis. Pattern Recog.})

@String(ECCV= {Eur. Conf. Comput. Vis.})

@String(NIPS= {Adv. Neural Inform. Process. Syst.})

@String(ICLR = {Int. Conf. Learn. Represent.})

@String(CVPR  = {CVPR})

@String(ECCV  = {ECCV})

@String(NIPS  = {NeurIPS})

@String(ICLR  = {ICLR})

@inproceedings{liu2023llava,
 author = {Liu, Haotian and Li, Chunyuan and Wu, Qingyang and Lee, Yong Jae},
 booktitle = {Advances in Neural Information Processing Systems},
 editor = {A. Oh and T. Naumann and A. Globerson and K. Saenko and M. Hardt and S. Levine},
 pages = {34892--34916},
 publisher = {Curran Associates, Inc.},
 title = {Visual Instruction Tuning},
 url = {https://proceedings.neurips.cc/paper_files/paper/2023/file/6dcf277ea32ce3288914faf369fe6de0-Paper-Conference.pdf},
 volume = {36},
 year = {2023}
}

@inproceedings{li2023llavamedNeurIPS,
 author = {Li, Chunyuan and Wong, Cliff and Zhang, Sheng and Usuyama, Naoto and Liu, Haotian and Yang, Jianwei and Naumann, Tristan and Poon, Hoifung and Gao, Jianfeng},
 booktitle = {Advances in Neural Information Processing Systems},
 editor = {A. Oh and T. Naumann and A. Globerson and K. Saenko and M. Hardt and S. Levine},
 pages = {28541--28564},
 publisher = {Curran Associates, Inc.},
 title = {LLaVA-Med: Training a Large Language-and-Vision Assistant for Biomedicine in One Day},
 url = {https://proceedings.neurips.cc/paper_files/paper/2023/file/5abcdf8ecdcacba028c6662789194572-Paper-Datasets_and_Benchmarks.pdf},
 volume = {36},
 year = {2023}
}

@InProceedings{seyfioglu2024quiltcvpr,
    author    = {Seyfioglu, Mehmet Saygin and Ikezogwo, Wisdom O. and Ghezloo, Fatemeh and Krishna, Ranjay and Shapiro, Linda},
    title     = {Quilt-LLaVA: Visual Instruction Tuning by Extracting Localized Narratives from Open-Source Histopathology Videos},
    booktitle = {Proceedings of the IEEE/CVF Conference on Computer Vision and Pattern Recognition (CVPR)},
    month     = {June},
    year      = {2024},
    pages     = {13183-13192}
}

@article{wisefuse,
  title={WISE-FUSE: Efficient Whole Slide Image Encoding via Coarse-to-Fine Patch Selection with VLM and LLM Knowledge Fusion},
  author={Shin, Yonghan and Kim, SeungKyu and Jeong, Won-Ki},
  journal={arXiv preprint arXiv:2508.14537},
  year={2025}
}

@article{mamba,
  title={Mamba: Linear-Time Sequence Modeling with Selective State Spaces},
  author={Gu, Albert and Dao, Tri},
  journal={arXiv preprint arXiv:2312.00752},
  year={2023}
}

@inproceedings{
hu2022lora,
title={Lo{RA}: Low-Rank Adaptation of Large Language Models},
author={Edward J Hu and Yelong Shen and Phillip Wallis and Zeyuan Allen-Zhu and Yuanzhi Li and Shean Wang and Lu Wang and Weizhu Chen},
booktitle={International Conference on Learning Representations},
year={2022},
url={https://openreview.net/forum?id=nZeVKeeFYf9},
}

@inproceedings{zheng2025m3amba,
  title={M3amba: Memory mamba is all you need for whole slide image classification},
  author={Zheng, Tingting and Jiang, Kui and Xiao, Yi and Zhao, Sicheng and Yao, Hongxun},
  booktitle={Proceedings of the IEEE/CVF Conference on Computer Vision and Pattern Recognition},
  pages={15601--15610},
  year={2025}
}

@inproceedings{zheng2025gmmamba,
  title={GMMamba: Group Masking Mamba for Whole Slide Image Classification},
  author={Zheng, Tingting and Yao, Hongxun and Jiang, Kui and Xiao, Yi and Zhao, Sicheng},
  booktitle={Proceedings of the IEEE/CVF International Conference on Computer Vision},
  pages={9935--9944},
  year={2025}
}

@inproceedings{alvar2025divprune,
  title={Divprune: Diversity-based visual token pruning for large multimodal models},
  author={Alvar, Saeed Ranjbar and Singh, Gursimran and Akbari, Mohammad and Zhang, Yong},
  booktitle={Proceedings of the Computer Vision and Pattern Recognition Conference},
  pages={9392--9401},
  year={2025}
}

@inproceedings{guo2025focus,
  title={Focus: Knowledge-enhanced adaptive visual compression for few-shot whole slide image classification},
  author={Guo, Zhengrui and Xiong, Conghao and Ma, Jiabo and Sun, Qichen and Feng, Lishuang and Wang, Jinzhuo and Chen, Hao},
  booktitle={Proceedings of the Computer Vision and Pattern Recognition Conference},
  pages={15590--15600},
  year={2025}
}

@article{chen2026tc,
  title={Tc-ssa: Token compression via semantic slot aggregation for gigapixel pathology reasoning},
  author={Chen, Zhuo and Young, Shawn and Xu, Lijian},
  journal={arXiv preprint arXiv:2603.01143},
  year={2026}
}

@article{lyu2025efficient,
  title={Efficient whole slide pathology vqa via token compression},
  author={Lyu, Weimin and Hu, Qingqiao and Qi, Kehan and Shi, Zhan and Huang, Wentao and Gupta, Saumya and Chen, Chao},
  journal={arXiv preprint arXiv:2507.14497},
  year={2025}
}

@InProceedings{pathalign,
  title = 	 {PathAlign: A vision–language model for whole slide images in histopathology},
  author =       {Ahmed, Faruk and Sellergen, Andrew and Yang, Lin and Xu, Shawn and Babenko, Boris and Ward, Abbi and Olson, Niels and Mohtashamian, Arash and Matias, Yossi and Corrado, Greg S. and Duong, Quang and Webster, Dale R. and Shetty, Shravya and Golden, Daniel and Liu, Yun and Steiner, David F. and Wulczyn, Ellery},
  booktitle = 	 {Proceedings of the MICCAI Workshop on Computational Pathology},
  pages = 	 {72--108},
  year = 	 {2024},
  editor = 	 {Ciompi, Francesco and Khalili, Nadieh and Studer, Linda and Poceviciute, Milda and Khan, Amjad and Veta, Mitko and Jiao, Yiping and Haj-Hosseini, Neda and Chen, Hao and Raza, Shan and Minhas, FayyazZlobec, Inti and Burlutskiy, Nikolay and Vilaplana, Veronica and Brattoli, Biagio and Muller, Henning and Atzori, Manfredo and Raza, Shan and Minhas, Fayyaz},
  volume = 	 {254},
  series = 	 {Proceedings of Machine Learning Research},
  month = 	 {06 Oct},
  publisher =    {PMLR},
  url = 	 {https://proceedings.mlr.press/v254/ahmed24a.html}
}

@inproceedings{blip2,
author = {Li, Junnan and Li, Dongxu and Savarese, Silvio and Hoi, Steven},
title = {BLIP-2: bootstrapping language-image pre-training with frozen image encoders and large language models},
year = {2023},
publisher = {JMLR.org},
booktitle = {Proceedings of the 40th International Conference on Machine Learning},
articleno = {814},
numpages = {13},
location = {Honolulu, Hawaii, USA},
series = {ICML'23}
}

@inproceedings{chen2025slidechat,
  title={Slidechat: A large vision-language assistant for whole-slide pathology image understanding},
  author={Chen, Ying and Wang, Guoan and Ji, Yuanfeng and Li, Yanjun and Ye, Jin and Li, Tianbin and Hu, Ming and Yu, Rongshan and Qiao, Yu and He, Junjun},
  booktitle={2025 IEEE/CVF Conference on Computer Vision and Pattern Recognition (CVPR)},
  pages={5134--5143},
  year={2025},
  organization={IEEE}
}

@inproceedings{mmp2024,
author = {Song, Andrew H. and Chen, Richard J. and Jaume, Guillaume and Vaidya, Anurag and Baras, Alexander S. and Mahmood, Faisal},
title = {Multimodal prototyping for cancer survival prediction},
year = {2024},
publisher = {JMLR.org},
booktitle = {Proceedings of the 41st International Conference on Machine Learning},
articleno = {1872},
numpages = {24},
location = {Vienna, Austria},
series = {ICML'24}
}

@inproceedings{liang2025wsi,
  title={Wsi-llava: A multimodal large language model for whole slide image},
  author={Liang, Yuci and Lyu, Xinheng and Chen, Wenting and Ding, Meidan and Zhang, Jipeng and He, Xiangjian and Wu, Song and Xing, Xiaohan and Yang, Sen and Wang, Xiyue and others},
  booktitle={Proceedings of the IEEE/CVF International Conference on Computer Vision},
  pages={22718--22727},
  year={2025}
}

@inproceedings{li2021dual,
  title={Dual-stream multiple instance learning network for whole slide image classification with self-supervised contrastive learning},
  author={Li, Bin and Li, Yin and Eliceiri, Kevin W},
  booktitle={Proceedings of the IEEE/CVF conference on computer vision and pattern recognition},
  pages={14318--14328},
  year={2021}
}

@inproceedings{transmil,
 author = {Shao, Zhuchen and Bian, Hao and Chen, Yang and Wang, Yifeng and Zhang, Jian and Ji, Xiangyang and zhang, yongbing},
 booktitle = {Advances in Neural Information Processing Systems},
 editor = {M. Ranzato and A. Beygelzimer and Y. Dauphin and P.S. Liang and J. Wortman Vaughan},
 pages = {2136--2147},
 publisher = {Curran Associates, Inc.},
 title = {TransMIL: Transformer based Correlated Multiple Instance Learning for Whole Slide Image Classification},
 url = {https://proceedings.neurips.cc/paper_files/paper/2021/file/10c272d06794d3e5785d5e7c5356e9ff-Paper.pdf},
 volume = {34},
 year = {2021}
}

@article{Lu2021,
  author  = {Lu, Ming Y. and Williamson, Drew F. K. and Chen, Tiffany Y. and Chen, Richard J. and Barbieri, Matteo and Mahmood, Faisal},
  title   = {Data-efficient and weakly supervised computational pathology on whole-slide images},
  journal = {Nature Biomedical Engineering},
  year    = {2021},
  volume  = {5},
  number  = {6},
  pages   = {555--570},
  doi     = {10.1038/s41551-020-00682-w},
  url     = {https://doi.org/10.1038/s41551-020-00682-w}
}

@inproceedings{li2024dynamic,
  title={Dynamic Graph Representation with Knowledge-aware Attention for Histopathology Whole Slide Image Analysis},
  author={Li, Jiawen and Chen, Yuxuan and Chu, Hongbo and Sun, Qiehe and Guan, Tian and Han, Anjia and He, Yonghong},
  booktitle={Proceedings of the IEEE/CVF Conference on Computer Vision and Pattern Recognition},
  pages={11323--11332},
  year={2024}
}

@inproceedings{zhang20252dmamba,
  title={2dmamba: Efficient state space model for image representation with applications on giga-pixel whole slide image classification},
  author={Zhang, Jingwei and Nguyen, Anh Tien and Han, Xi and Trinh, Vincent Quoc-Huy and Qin, Hong and Samaras, Dimitris and Hosseini, Mahdi S},
  booktitle={Proceedings of the Computer Vision and Pattern Recognition Conference},
  pages={3583--3592},
  year={2025}
}

@InProceedings{mambamil,
        author = { Yang, Shu and Wang, Yihui and Chen, Hao},
        title = { { MambaMIL: Enhancing Long Sequence Modeling with Sequence Reordering in Computational Pathology } },
        booktitle = {proceedings of Medical Image Computing and Computer Assisted Intervention -- MICCAI 2024},
        year = {2024},
        publisher = {Springer Nature Switzerland},
        volume = {LNCS 15004},
        month = {October},
        page = {296 -- 306},
}

@InProceedings{ilse2018abmil,
  title = 	 {Attention-based Deep Multiple Instance Learning},
  author =       {Ilse, Maximilian and Tomczak, Jakub and Welling, Max},
  booktitle = 	 {Proceedings of the 35th International Conference on Machine Learning},
  pages = 	 {2127--2136},
  year = 	 {2018},
  editor = 	 {Dy, Jennifer and Krause, Andreas},
  volume = 	 {80},
  series = 	 {Proceedings of Machine Learning Research},
  month = 	 {10--15 Jul},
  publisher =    {PMLR},
  url = 	 {https://proceedings.mlr.press/v80/ilse18a.html}
}

@inproceedings{zhang2022dtfd,
  title={Dtfd-mil: Double-tier feature distillation multiple instance learning for histopathology whole slide image classification},
  author={Zhang, Hongrun and Meng, Yanda and Zhao, Yitian and Qiao, Yihong and Yang, Xiaoyun and Coupland, Sarah E and Zheng, Yalin},
  booktitle={Proceedings of the IEEE/CVF conference on computer vision and pattern recognition},
  pages={18802--18812},
  year={2022}
}

@article{qwen25,
  title={Qwen2 technical report},
  author={Yang, An and Yang, Baosong and Hui, Binyuan and Zheng, Bo and Yu, Bowen and Zhou, Chang and Li, Chengpeng and Li, Chengyuan and Liu, Dayiheng and Huang, Fei and others},
  journal={arXiv preprint arXiv:2407.10671},
  year={2024}
}

@article{lu2024conch,
  author  = {Lu, Ming Y. and Chen, Bowen and Williamson, Drew F. K. and Chen, Richard J. and Liang, Ivy and Ding, Tong and Jaume, Guillaume and Odintsov, Igor and Zhang, Andrew and Le, Long Phi and Gerber, Georg and Parwani, Anil V. and Mahmood, Faisal},
  title   = {A visual-language foundation model for computational pathology},
  journal = {Nature Medicine},
  year    = {2024},
  volume  = {30},
  number  = {3},
  pages   = {863--874},
  doi     = {10.1038/s41591-024-02856-4}
}

@inproceedings{bolya2022tome,
  title={Token Merging: Your {ViT} but Faster},
  author={Bolya, Daniel and Fu, Cheng-Yang and Dai, Xiaoliang and Zhang, Peizhao and Feichtenhofer, Christoph and Hoffman, Judy},
  booktitle={International Conference on Learning Representations},
  year={2023},
}

@inproceedings{fastv,
author = {Chen, Liang and Zhao, Haozhe and Liu, Tianyu and Bai, Shuai and Lin, Junyang and Zhou, Chang and Chang, Baobao},
title = {An Image is Worth 1/2 Tokens After Layer 2: Plug-and-Play Inference Acceleration for Large Vision-Language Models},
year = {2024},
isbn = {978-3-031-73003-0},
publisher = {Springer-Verlag},
address = {Berlin, Heidelberg},
url = {https://doi.org/10.1007/978-3-031-73004-7_2},
doi = {10.1007/978-3-031-73004-7_2},
booktitle = {Computer Vision – ECCV 2024: 18th European Conference, Milan, Italy, September 29–October 4, 2024, Proceedings, Part LXXXI},
pages = {19–35},
numpages = {17},
location = {Milan, Italy}
}

@inproceedings{huang2026act,
  title={Act Like a Pathologist: Tissue-Aware Whole Slide Image Reasoning},
  author={Huang, Wentao and Lyu, Weimin and Lou, Peiliang and Hu, Qingqiao and Hu, Xiaoling and Abousamra, Shahira and Han, Wenchao and Guo, Ruifeng and Zhou, Jiawei and Chen, Chao and others},
  booktitle={Proceedings of the IEEE/CVF Conference on Computer Vision and Pattern Recognition},
  pages={6972--6981},
  year={2026}
}

@article{gpt4o,
  title={Gpt-4 technical report},
  author={Achiam, Josh and Adler, Steven and Agarwal, Sandhini and Ahmad, Lama and Akkaya, Ilge and Aleman, Florencia Leoni and Almeida, Diogo and Altenschmidt, Janko and Altman, Sam and Anadkat, Shyamal and others},
  journal={arXiv preprint arXiv:2303.08774},
  year={2023}
}

@misc{rajbhandari2020zero,
author = {Rajbhandari, Samyam and Rasley, Jeff and Ruwase, Olatunji and He, Yuxiong},
title = {ZeRO: Memory Optimizations Toward Training Trillion Parameter Models},
howpublished = {ArXiv},
year = {2020},
month = {May},
url = {https://www.microsoft.com/en-us/research/publication/zero-memory-optimizations-toward-training-trillion-parameter-models/},
}

@inproceedings{dao2023flashattention2,
  title={Flash{A}ttention-2: Faster Attention with Better Parallelism and Work Partitioning},
  author={Dao, Tri},
  booktitle={International Conference on Learning Representations (ICLR)},
  year={2024},
}

@article{song2023ai,
  author  = {Song, Andrew H. and Jaume, Guillaume and Williamson, Drew F. K. and Lu, Ming Y. and Vaidya, Anurag and Miller, Tiffany R. and Mahmood, Faisal},
  title   = {Artificial intelligence for digital and computational pathology},
  journal = {Nature Reviews Bioengineering},
  year    = {2023},
  volume  = {1},
  pages   = {930--949},
  doi     = {10.1038/s44222-023-00096-8}
}

@article{niazi2019digital,
  author  = {Niazi, M. Khalid Khan and Parwani, Anil V. and Gurcan, Metin N.},
  title   = {Digital pathology and artificial intelligence},
  journal = {The Lancet Oncology},
  year    = {2019},
  volume  = {20},
  number  = {5},
  pages   = {e253--e261},
  doi     = {10.1016/S1470-2045(19)30154-8}
}

@article{lu2021origins,
  author  = {Lu, Ming Y. and Chen, Tiffany Y. and Williamson, Drew F. K. and Zhao, Melissa and Shady, Maha and Lipkova, Jana and Mahmood, Faisal},
  title   = {AI-based pathology predicts origins for cancers of unknown primary},
  journal = {Nature},
  year    = {2021},
  volume  = {594},
  number  = {7861},
  pages   = {106--110},
  doi     = {10.1038/s41586-021-03512-4}
}

@article{campanella2019clinical,
  author  = {Campanella, Gabriele and Hanna, Matthew G. and Geneslaw, Luke and Miraflor, Allen and Silva, Vitor Werneck Krauss and Busam, Klaus J. and Brogi, Edi and Reuter, Victor E. and Klimstra, David S. and Fuchs, Thomas J.},
  title   = {Clinical-grade computational pathology using weakly supervised deep learning on whole slide images},
  journal = {Nature Medicine},
  year    = {2019},
  volume  = {25},
  number  = {8},
  pages   = {1301--1309},
  doi     = {10.1038/s41591-019-0508-1}
}

@InProceedings{DuaMin_Knowledgeguided_MICCAI2025,
    author = { Duan, Minghong AND Yang, Zhiwei AND Ma, Yingfan AND Wang, Manning AND Song, Zhijian},
    title = { { Knowledge-guided Multi-scale Graph Mamba for Whole Slide Image Classification } },
    booktitle = {proceedings of Medical Image Computing and Computer Assisted Intervention -- MICCAI 2025},
    year = {2025},
    publisher = {Springer Nature Switzerland},
    volume = {LNCS 15971},
    month = {September},
    page = {437 -- 447},
}

@inproceedings{higt,
author = {Guo, Ziyu and Zhao, Weiqin and Wang, Shujun and Yu, Lequan},
title = {HIGT: Hierarchical Interaction Graph-Transformer for Whole Slide Image Analysis},
year = {2023},
isbn = {978-3-031-43986-5},
publisher = {Springer-Verlag},
address = {Berlin, Heidelberg},
url = {https://doi.org/10.1007/978-3-031-43987-2_73},
doi = {10.1007/978-3-031-43987-2_73},
booktitle = {Medical Image Computing and Computer Assisted Intervention – MICCAI 2023: 26th International Conference, Vancouver, BC, Canada, October 8–12, 2023, Proceedings, Part VI},
pages = {755–764},
numpages = {10},
location = {Vancouver, BC, Canada}
}

@inproceedings{LiRethinking,
author = {Li, Honglin and Zhang, Yunlong and Chen, Pingyi and Shui, Zhongyi and Zhu, Chenglu and Yang, Lin},
title = {Rethinking transformer for long contextual histopathology whole slide image analysis},
year = {2024},
isbn = {9798331314385},
publisher = {Curran Associates Inc.},
address = {Red Hook, NY, USA},
booktitle = {Proceedings of the 38th International Conference on Neural Information Processing Systems},
articleno = {3219},
numpages = {31},
location = {Vancouver, BC, Canada},
series = {NIPS '24}
}

@InProceedings{Alawode_2026_CVPR,
    author    = {Alawode, Basit and Mahmood, Arif and Al Radi, Muaz Khalifa and Albastaki, Shahad and Khan, Asim and Bilal, Muhammad and Abdalla, Moshira Ali and Bennamoun, Mohammed and Javed, Sajid},
    title     = {MLLM-HWSI: A Multimodal Large Language Model for Hierarchical Whole Slide Image Understanding},
    booktitle = {Proceedings of the IEEE/CVF Conference on Computer Vision and Pattern Recognition (CVPR)},
    month     = {June},
    year      = {2026},
    pages     = {13732-13743}
}

@article{he2024meddr,
  title={Meddr: Diagnosis-guided bootstrapping for large-scale medical vision-language learning},
  author={He, Sunan and Nie, Yuxiang and Chen, Zhixuan and Cai, Zhiyuan and Wang, Hongmei and Yang, Shu and Chen, Hao},
  journal={arXiv preprint arXiv:2404.15127},
  volume={1},
  number={3},
  pages={6},
  year={2024}
}

@inproceedings{chen2024wsivqa,
  title={{WSI-VQA}: Interpreting Whole Slide Images by Generative Visual Question Answering},
  author={Chen, Pingyi and Li, Honglin and Zhu, Chenglu and Zheng, Sunyi and Shui, Zhongyi and Yang, Lin},
  booktitle={Proceedings of the European Conference on Computer Vision (ECCV)},
  year={2024},
}

@article{lloyd1982kmeans,
  title={Least Squares Quantization in {PCM}},
  author={Lloyd, Stuart P.},
  journal={IEEE Transactions on Information Theory},
  volume={28},
  number={2},
  pages={129--137},
  year={1982}
}

@inproceedings{chen2021whole,
  title={Whole Slide Images Are 2D Point Clouds: Context-Aware Survival Prediction Using Patch-Based Graph Convolutional Networks},
  author={Chen, Richard J. and Lu, Ming Y. and Shaban, Muhammad and Chen, Chengkuan and Chen, Tiffany Y. and Williamson, Drew F. K. and Mahmood, Faisal},
  booktitle={Medical Image Computing and Computer Assisted Intervention (MICCAI)},
  pages={339--349},
  year={2021}
}

@inproceedings{li2024wikg,
  title={{WiKG}: Dynamic Knowledge Graph Learning for Whole Slide Image Analysis},
  author={Li, Lipei and Tang, Yanfen and Yao, Lianghui and Guo, Zhenhua and Lu, Yang and Chen, Chengkuan and Zhong, Chen and Lu, Ming Y.},
  booktitle={Proceedings of the IEEE/CVF Conference on Computer Vision and Pattern Recognition (CVPR)},
  year={2024}
}

@inproceedings{yu2024slidegcd,
  title={{SlideGCD}: Slide-based Graph Collaborative Distillation for Whole Slide Image Classification},
  author={Yu, Tong and Tang, Liang and Pan, Dazheng and others},
  booktitle={Medical Image Computing and Computer Assisted Intervention (MICCAI)},
  year={2024}
}

@article{lu2024pathchat,
  title={A multimodal generative {AI} copilot for human pathology},
  author={Lu, Ming Y. and Chen, Bowen and Williamson, Drew F. K. and Chen, Richard J.
          and Zhao, Melissa and Chow, Aaron K. and Ikemura, Kenji and Kim, Ahrong
          and Pouli, Dimitra and Patel, Ankush and others},
  journal={Nature},
  volume={634},
  number={8033},
  pages={466--473},
  year={2024},
  doi={10.1038/s41586-024-07618-3}
}

@article{chen2024uni,
  title={Towards a General-Purpose Foundation Model for Computational Pathology},
  author={Chen, Richard J. and Ding, Tong and Lu, Ming Y. and Williamson, Drew F. K.
          and Jaume, Guillaume and Chen, Bowen and Zhang, Andrew and Shao, Daniel
          and Song, Andrew H. and Shaban, Muhammad and others},
  journal={Nature Medicine},
  year={2024},
  publisher={Nature Publishing Group}
}

@inproceedings{chen2022hipt,
  title={Scaling Vision Transformers to Gigapixel Images via Hierarchical Self-Supervised Learning},
  author={Chen, Richard J. and Chen, Chengkuan and Li, Yicong and Chen, Tiffany Y.
          and Trister, Andrew D. and Krishnan, Ravi Gottumukkala and Mahmood, Faisal},
  booktitle={Proceedings of the IEEE/CVF Conference on Computer Vision and Pattern Recognition},
  pages={16144--16155},
  year={2022},
  doi={10.1109/CVPR52688.2022.01777}
}

@article{wang2024chief,
  title={A foundation model for generalizable cancer detection from pathology images},
  author={Wang, Xiyue and Zhao, Junhan and Manek, Raya and Bhatt, Deval
          and Hao, Yuanhan and Napolitano, Giorgio and others},
  journal={Nature},
  year={2024},
  volume={634},
  pages={970--978},
  doi={10.1038/s41586-024-07894-z}
}

\appendix

\section{Full Mathematical Formulation}
\label{app:formulation}

This appendix provides the complete layer-wise formulation of PathMambaVLM in
pipeline order, supplementing the condensed derivations in
\cref{sec:method:smm,sec:method:cgf,sec:method:dgm,sec:method:projector,sec:method:loss}.

\subsection{Mamba and BiMamba Preliminaries}

Mamba \citep{mamba} is a selective state space model that processes a sequence via
a learned recurrence with input-dependent parameters.
At each step $t$, the hidden state $\mathbf{h}_t$ and output $\mathbf{y}_t$ are:
\begin{align}
\mathbf{h}_t &= \bar{\mathbf{A}}\,\mathbf{h}_{t-1}
               + \bar{\mathbf{B}}_t\,\mathbf{x}_t,
\label{eq:mamba_h} \\
\mathbf{y}_t &= \mathbf{C}_t\,\mathbf{h}_t,
\label{eq:mamba_y}
\end{align}
where $\bar{\mathbf{A}}$ and $\bar{\mathbf{B}}_t$ are the discretized state and
input matrices obtained via zero-order hold.
Unlike Transformers, Mamba scales linearly with sequence length.
BiMamba scans in both forward and reverse directions and sums the outputs, reducing
but not eliminating order sensitivity.

\subsection{Spatial Grouping and Raster-Scan Ordering}

The $N$ patch embeddings $\mathbf{X}$ are partitioned by applying Lloyd's K-Means
to either 2D centroid coordinates or CONCH features (\cref{eq:kmeans}).
For slides with fewer than $G \cdot p_{\min}$ patches (minimum $p_{\min}$ patches
per group), $G$ is adaptively reduced.
Groups are sorted by spatial centroid in raster-scan order (\cref{eq:raster}).

\subsection{Selective Masking Mamba (SMM): Extended Derivation}

Each group $g$ undergoes the two-pass BiMamba procedure defined in
\cref{eq:bimamba1,eq:scores,eq:bimamba2}.
The attention scoring head uses a two-layer network with hidden dimension
$d_h = \lfloor d/2 \rfloor$ and a $\tanh$ nonlinearity following the ABMIL
formulation \citep{ilse2018abmil}.
After masking, residual connections are maintained between all BiMamba layers.
The final attention pooling (\cref{eq:beta,eq:imm_pool}) uses an independently
re-parameterized two-layer scoring structure.

\subsection{Detached Group Memory (DGM): Extended Derivation}

The DGM read step uses standard multi-head cross-attention with the enriched group
vector as the query and the bank slots as keys and values:
\begin{equation}
\mathbf{f}^{g,\mathrm{attn}}_{\mathrm{SMM}} =
\mathrm{CrossAttn}(\mathbf{f}^g_{\mathrm{SMM}},\; \mathcal{M},\; \mathcal{M}).
\label{eq:dmb_read}
\end{equation}
The bank is initialized with $K$ zero vectors. During the first $K$ groups,
the bank fills sequentially before eviction begins.
The confidence predictor is a two-layer MLP mapping
$\mathbf{f}^{g*}_{\mathrm{SMM}}$ to a scalar via sigmoid:
\begin{equation}
\hat{y}_g = \sigma\!\left(
  \mathbf{w}_2^\top\,\mathrm{ReLU}(\mathbf{W}_1\,\mathbf{f}^{g*}_{\mathrm{SMM}}
  + \mathbf{b}_1) + b_2
\right).
\label{eq:grouphead}
\end{equation}
Gradient detachment is applied to bank contents during the read step in
\cref{eq:dmb_read} to prevent $G$-step gradient chaining.

\subsection{Training Objective: Extended Derivation}

The full Stage-1 objective is given in \cref{eq:loss,eq:lgen,eq:lcontrast}.
In Stage 2, $\lambda = 0$ and only $\mathcal{L}_{\mathrm{gen}}$ is optimized.
The LoRA adapter matrices $\Delta\mathbf{W} = \mathbf{B}\mathbf{A}$ have
$r = 128$, $\alpha = 256$, and are initialized with $\mathbf{A}$ drawn from
$\mathcal{N}(0, 0.01)$ and $\mathbf{B} = \mathbf{0}$.
The effective learning rate scale is $\alpha / r = 2.0$.

\section{Reproducibility Checklist}
\label{app:reproducibility}

\begin{longtable}{p{0.55\linewidth}p{0.38\linewidth}}
\toprule
Item & Value / Reference \\
\midrule
\endhead
\midrule
\multicolumn{2}{r}{\small(continued on next page)}
\endfoot
\bottomrule
\endlastfoot
Vision encoder & CONCH \citep{lu2024conch} \\
Language backbone & Qwen2.5-7B-Instruct \citep{qwen25} \\
Patch size & $224\times224$\,px \\
Magnification & $20\times$ \\
Background removal & CLAM \citep{Lu2021} \\
Feature dimension $d$ & 512 \\
LLM embedding dimension $D$ & 3584 (Qwen2.5-7B) \\
Groups $G$ & 20 \\
BiMamba layers $L$ & 4 \\
Mask ratio $m_r$ & 0.1 \\
DGM slots $K$ & 8 \\
K-Means seed & 42 \\
Max patches $N$ & 40{,}960 \\
Stage-1 LR schedule & $3\times10^{-4}$ cosine \\
Stage-1 epochs & 3 \\
Stage-1 effective batch & 8 \\
Stage-1 training data & 4,181 SlideInstruct captions \\
Stage-1 GPU & $1\times$A100-40\,GB \\
Stage-1 duration & $\approx$3 hours \\
Stage-1 trainable params & 52.52\,M (base) / 54.17\,M (+DGM) \\
Stage-2 LR schedule & $2\times10^{-5}$ cosine \\
Stage-2 epochs & 1 \\
Stage-2 effective batch & 4 (1 per device $\times$ 4 grad.\ accum.) \\
Stage-2 training data & 175,734 instruction-following pairs \\
Stage-2 GPU & $2\times$A100-40\,GB \\
Stage-2 duration & $\approx$32 hours \\
LoRA rank $r$ / alpha $\alpha$ & 128 / 256 \\
LoRA dropout & 0.05 \\
LoRA target modules & all linear layers \\
Contrastive weight $\lambda$ & 0.1 (Stage 1) / 0.0 (Stage 2) \\
InfoNCE temperature $\tau$ & 0.07 \\
Optimizer & AdamW \\
Distributed training & DeepSpeed ZeRO-2 \citep{rajbhandari2020zero} \\
Attention & FlashAttention-2 \citep{dao2023flashattention2} \\
Decoding & Greedy (temperature = 0) \\
Bootstrap resamples & 1,000 (CPTAC, WsiVQA$^{\star}$) \\
Code repository & \url{https://github.com/tien02/pathmamba-vlm} \\
\end{longtable}

\noindent\textbf{Open items.}
The adaptive $G$-reduction threshold (minimum patches per group $p_{\min}$) is
documented in the released configuration file.
Mask ratio sensitivity (\cref{sec:ablation:mask}) has not been ablated in Stage-2
experiments.

\section{External OOD Results: Full CPTAC and WSI-VQA Breakdowns}
\label{app:ood}

\cref{tab:cptac_full} reports per-cohort accuracy on SlideBench-VQA (CPTAC)
across four non-TCGA cohorts: CM, LSCC, LUAD, and UCEC.
\cref{tab:wsivqa_protocols} reports WSI-VQA accuracy under three patient-overlap
protocols, including the patient-disjoint WsiVQA$^{\star}$ subset used in the
main comparison.

On CPTAC, PathMambaVLM+DGM overall ($51.2\%$) is comparable to SlideChat
($51.7\%$). Per-cohort results reveal a mixed pattern: PathMambaVLM+DGM leads on
CM ($66.8\%$ vs.\ $48.7\%$) and LUAD ($53.3\%$ vs.\ $41.8\%$), while SlideChat
retains a large advantage on UCEC ($48.2\%$ vs.\ $26.5\%$), consistent with the
failure mode discussed in \cref{sec:discussion:focal}.
On WSI-VQA, accuracy is stable across contamination levels ($67.25\%$ unfiltered,
$66.47\%$ contaminated subset), and rises slightly to $69.75\%$ on the
patient-disjoint WsiVQA$^{\star}$ subset, suggesting the model does not benefit
disproportionately from training-set overlap.

\begin{table}[t]
\centering
\resizebox{\columnwidth}{!}{%
\begin{tabular}{lccccc}
\toprule
Method & CM & LSCC & LUAD & UCEC & Overall \\
\midrule
LLaVA-Med          & 33.1 & 6.8  & 13.4 & 20.0 & 18.3 \\
Quilt-LLaVA        & 18.1 & 8.5  & 21.5 & 20.0 & 17.0 \\
GPT-4o             & 21.8 & 50.0 & 37.0 & 23.4 & 33.0 \\
MedDr              & 41.8 & 41.4 & 23.6 & \underline{36.4} & 35.8 \\
SlideChat          & 48.7\,$\pm$\,6.7 & \textbf{68.1\,$\pm$\,6.0} & \underline{41.8\,$\pm$\,6.6} & \textbf{48.2\,$\pm$\,6.7} & \textbf{51.7\,$\pm$\,3.3} \\
\midrule
PathMambaVLM       & \underline{65.0\,$\pm$\,6.3} & 31.7\,$\pm$\,5.9 & 41.7\,$\pm$\,6.4 & 35.0\,$\pm$\,6.1 & 43.3\,$\pm$\,3.2 \\
PathMambaVLM+DGM   & \textbf{66.8\,$\pm$\,5.9} & \underline{58.0\,$\pm$\,6.4} & \textbf{53.3\,$\pm$\,6.7} & 26.5\,$\pm$\,5.8 & \underline{51.2\,$\pm$\,3.2} \\
\bottomrule
\end{tabular}}
\caption{CPTAC accuracy (\%) by cohort.
Patch-model baselines from \citet{chen2025slidechat}.
SlideChat and PathMambaVLM rows report mean\,$\pm$\,s.d.\ from 1{,}000 bootstrap
resamples.
\textbf{Bold}: best. \underline{Underline}: second best.}
\label{tab:cptac_full}
\end{table}

\begin{table}[t]
\centering
\small
\begin{tabular}{lcc}
\toprule
Protocol & $N$ & PathMambaVLM \\
\midrule
Full test (unfiltered)                      & 390 & 67.25\,$\pm$\,2.33 \\
Contaminated (overlap SlideInstruct train)  & 311 & 66.47\,$\pm$\,2.70 \\
\textbf{WsiVQA$^{\star}$ (patient-disjoint)} & \textbf{79} & \textbf{69.75\,$\pm$\,5.23} \\
\bottomrule
\end{tabular}
\caption{WSI-VQA accuracy (\%) under three sampling protocols.
Mean\,$\pm$\,s.d.\ from 1{,}000 bootstrap resamples.
\textbf{Bold}: patient-disjoint subset reported in \cref{tab:results_main}.}
\label{tab:wsivqa_protocols}
\end{table}

\end{document}